%% file: iclr2027_conference.tex
\documentclass[11pt, a4paper]{berkeley-cat}
\input{math_commands.tex}

\usepackage{hyperref}
\hypersetup{hidelinks}
\usepackage{url}
\usepackage{graphicx}
\usepackage{listings}
\usepackage{xcolor}
\usepackage{xspace}
\usepackage{longtable}
\usepackage{booktabs}
\usepackage{subcaption}
\usepackage{array}
\usepackage{wrapfig}
\usepackage[capitalise]{cleveref}
\usepackage{bbm}

\newcommand{\MethodName}{HARP\xspace}
\newcommand{\CriticName}{FLUTE\xspace}

\newcommand{\ba}{\mathbf{a}\space}
\newcommand{\bo}{\mathbf{o}\space}
\newcommand{\lst}{\mathbf{\ell}^{ll}}
\newcommand{\lhl}{\mathbf{\ell}}
\newcommand{\route}[1]{{\scriptsize\texttt{#1}}}
\newcommand{\piad}{$\pi_{0.5}^{AD}$\xspace}
\newcommand{\piadsteervla}{$\pi_{0.5}^{AD}-\mathrm{SteerVLA}$\xspace}

\definecolor{burntorange}{rgb}{0.8, 0.33, 0.0}
\definecolor{bluegray}{rgb}{0.4, 0.6, 0.8}
\definecolor{asparagus}{rgb}{0.53, 0.66, 0.42}

\definecolor{darkcerulean}{rgb}{0.03, 0.27, 0.6}
\definecolor{ferngreen}{rgb}{0.31, 0.47, 0.26}
\definecolor{darkcandyapplered}{rgb}{0.64, 0.0, 0.0}

\crefname{appendix}{Appendix}{appendices}
\Crefname{appendix}{Appendix}{Appendices}

\hypersetup{
    colorlinks=true,       
    linkcolor=burntorange,      
    citecolor=burntorange,    
    urlcolor=burntorange,      
    linktoc=all            
}

\title{HARP: Hindsight Reflection Autonomously Improves Robot Policies}

\author{Catherine Glossop%
  \thanks{\protect\raggedright Equal contribution. Please see the end of
    the paper for individual contributions. Corresponding author:
    \texttt{catherine\_glossop@berkeley.edu}}%
  \thanks{Project lead}}
\author{Celine Tan\protect\footnotemark[1]}
\author{Surya Krishnapillai}
\author{Kyle Stachowicz,}
\author{Sergey Levine}
\affil{University of California, Berkeley}

\begin{document}

\runningtitle{HARP: Hindsight Reflection Autonomously Improves Robot Policies}

\vspace{-1.0cm}
\teaserfigure{%
    \noindent
    \begin{minipage}{\linewidth}
        \centering
        \includegraphics[width=\linewidth]{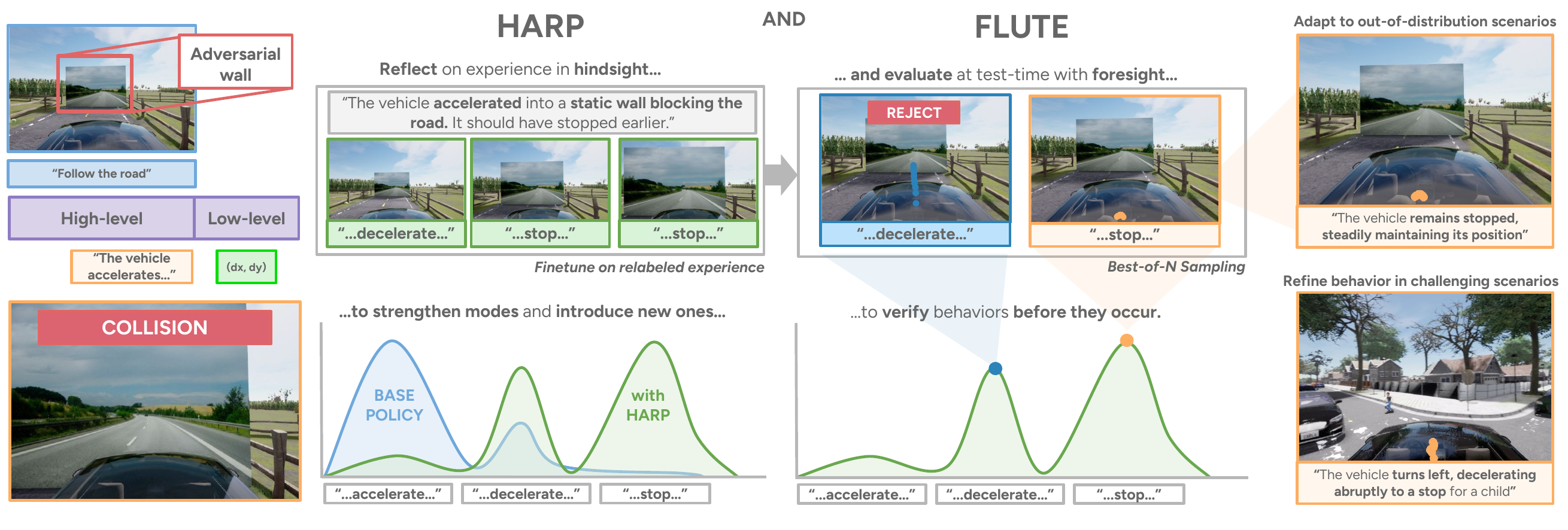}
        \captionof{figure}{%
            \textbf{\MethodName{} and \CriticName{} leverage VLM priors to drive policy improvement.}
            \MethodName{} uses a VLM's common-sense reasoning abilities to introduce
            and reinforce reasonable actions, and \CriticName{} leverages a VLM's
            spatial and semantic priors to evaluate and select proper actions at test time.%
        }
        \label{fig:teaser}
    \end{minipage}\par
}

\input{text/00-abstract}

\begingroup
  \renewcommand{\thefootnote}{\fnsymbol{footnote}}
  \maketitle
\endgroup

\input{text/01-intro}
\input{text/02-related-work}
\input{text/03-method}
\input{text/04a-setup}
\input{text/04b-results}

\input{text/05-discussion}
\input{text/06-ack}

\clearpage
\bibliography{iclr2027_conference}
\bibliographystyle{iclr2027_conference}

\newpage
\input{text/07-appendix}

\end{document}

%% file: math_commands.tex
\usepackage{amsmath,amsfonts,bm}

\def\eqref#1{equation~\ref{#1}}

\def\1{\bm{1}}

\DeclareMathAlphabet{\mathsfit}{\encodingdefault}{\sfdefault}{m}{sl}
\SetMathAlphabet{\mathsfit}{bold}{\encodingdefault}{\sfdefault}{bx}{n}



%% file: text/00-abstract.tex
\begin{abstract}
Real-world robot policies must operate in unseen settings and perform tasks beyond the support of their training data. While scaling up pretraining has enabled broadly capable robot policies, learning autonomously from experience allows policies to continually improve as they encounter new scenarios. A central challenge to achieving this is incorporating prior knowledge into the learning process, allowing robots to interpret their mistakes and determine how to improve their behavior with the benefit of \textbf{hindsight}. To address this, we introduce \MethodName, a general framework for autonomous improvement of language-conditioned robot policies through hindsight reflection. \MethodName uses the prior knowledge and semantic reasoning capabilities of a vision-language model to reflect on robot experience, determining which decisions led to successful outcomes, caused failures, or introduced risks even when no failure occurred. This feedback is converted into subtask-level corrections, aligned with an overall task strategy. These corrections supervise ongoing updates to a high-level policy, improving its ability to guide the language-conditioned low-level policy through subsequent interactions. To incorporate prior-knowledge guidance at inference time, we apply best-of-$N$ using a VLM-based \textbf{foresight} critic, which we term \CriticName, that judges the policy's outputs and selects the most promising candidate. We instantiate \MethodName and \CriticName for autonomous driving. Combined, they yield an \textbf{8.5\% improvement} over the base policy in driving performance on a challenging subset of the Bench2Drive benchmark and a \textbf{17.5\% improvement} on a subset of the Fail2Drive benchmark. For code, checkpoints, and more examples, please visit our website: \href{https://harp-flute.github.io/}{harp-flute.github.io}
\end{abstract}

%% file: text/01-intro.tex
\section{Introduction}
\label{sec:introduction}

Real-world robot policies require both broad generalization and the ability to improve from new experience. Large-scale pretraining provides a strong foundation for general-purpose capabilities, but adaptation enables robots to refine those capabilities to tackle the unexpected challenges they will inevitably encounter during deployment. Autonomous improvement also allows robot policies to continuously learn from their own experience, reducing the need for additional human demonstrations as robots encounter new tasks and environments. While reinforcement learning (RL) offers a general approach to improvement through autonomous interaction, it typically restricts feedback to scalar rewards. The RL \emph{policy} can be initialized with prior knowledge about the world through imitation learning, vision-language-action, or world-action model pre-training~\citep{black2026pi0visionlanguageactionflowmodel, kimOpenVLAOpenSourceVisionLanguageAction2024, ye2026worldactionmodelszeroshot}, but the \emph{improvement process} is not able to incorporate more complex feedback taking advantage of this prior knowledge. Scalar reward is inherently a low-bandwidth form of feedback: it cannot explicitly encode \textit{why} a certain strategy was ineffective or what the policy should have done instead, so policies are forced to rely on trial-and-error exploration to learn better behaviors. Not only does this process potentially require substantial interaction, but unsuccessful exploration can result in catastrophic failure. 

In contrast, humans make heavy use of prior knowledge not just for their initial attempts at a task, but for structuring the learning and self-improvement process, even on nominally successful interactions. For example, a driver who narrowly avoids a collision while driving through a yellow light might revise their strategy to be more attentive at yellow lights in the future, come to a stop earlier, or check for cross-traffic. This behavioral self-refinement is driven by semantics and reflection: detecting a potentially adverse event (the ``near-miss''), reflecting on what might have caused it (``I drove through a yellow light''), logically considering alternative courses of action (``I should have stopped''), and then changing the strategy in the future. Much of the knowledge in this process is gained outside of the agent's own driving experience and can be imported from other sources.

In this work, we show that pre-trained vision-language models (VLMs) can guide policy improvement in a similar fashion by leveraging their prior knowledge and reasoning capabilities to provide automated semantic feedback. To map the rich language feedback produced by a VLM to low-level control, we rely on hierarchical VLAs \citep{intelligence$p_05$VisionLanguageActionModel2025, Chen26-steerable-policies, fang2026molmoact2actionreasoningmodels, gao2026steervlasteeringvisionlanguageactionmodels}, which decouple decision-making into a high-level semantic policy that predicts intermediate subtasks and a steerable low-level controller conditioned on those subtasks. This hierarchical structure provides a natural interface for feedback: a standard VLM can express corrections as subtasks, which the low-level policy can convert into grounded actions. This setup effectively makes use of both the broad prior knowledge of the VLM and the grounded prior knowledge of the VLA.

We identify two natural points where VLMs can leverage their prior knowledge to refine robot policies: at training time via hindsight reflection and at inference time via foresight evaluation. We first introduce \textbf{H}indsight-guided \textbf{A}daptation for \textbf{R}obot \textbf{P}olicies (\textbf{\MethodName}), a framework for autonomously improving VLA policies through \emph{hindsight reflection}. As shown in~\cref{fig:teaser}, we first roll out a policy and collect windows of its behavior. A VLM coach then reviews this experience to identify decisions that contributed to undesirable outcomes or created potential risks, and proposes alternative subtask commands. By reviewing experiences in hindsight, the coach can assess decisions in light of their observed consequences. We use these proposed corrections to construct training examples and incrementally fine-tune the high-level policy, allowing it to improve over the course of interaction. While HARP can introduce new subtasks into a high-level policy's output distribution, it does not guarantee these subtasks will be selected at test time. To resolve this issue, we introduce \textbf{F}oresight-guided \textbf{L}anguage-action \textbf{U}tility for \textbf{T}est-time \textbf{E}valuation (\textbf{\CriticName}), the test-time counterpart of \MethodName. A VLM critic judges subtask proposals and their corresponding actions based on what outcomes they \emph{could} lead to, enabling best-of-$N$ rejection sampling. These two approaches are highly complementary: \MethodName ensures the desired behaviors can be generated by the high-level policy, and \CriticName verifies those behaviors at test time.

The main contribution of \MethodName is a framework that converts VLM hindsight feedback into subtask-level supervision to adapt policies during interaction. Using this supervision, \MethodName can guide a policy to improve from its experience, not only where it failed, but also where it could have done better. To our knowledge, \MethodName is the first application of hindsight coaching in robotics to autonomously improve VLAs. We instantiate \MethodName for autonomous driving, where decisions about yielding, passing, and responding to obstacles or other agents early on can significantly affect downstream outcomes. After instilling the high-level policy with the ability to produce strategically beneficial subtasks, we utilize \CriticName, best-of-$N$ with a powerful VLM critic, to evaluate the potential outcomes of proposed actions and ensure that beneficial adjustments are selected at test time. We evaluate \MethodName with and without \CriticName on challenging subsets of Bench2Drive~\citep{jia2024bench2drivemultiabilitybenchmarkingclosedloop} and Fail2Drive~\citep{gerstenecker2026fail2drivebenchmarkingclosedloopdriving}, comparing against the base policy and several behavior cloning and online adaptation baselines. We find that \MethodName and \CriticName in combination achieve 8.5\% and 17.5\% improvements on challenging subsets of the Bench2Drive and Fail2Drive benchmarks respectively, matching or greatly exceeding state-of-the-art behavior cloning baselines. 

%% file: text/02-related-work.tex
\section{Related Work}
\label{sec:background}

\textbf{Language-conditioned and hierarchical robot policies.}
Language-conditioned policies provide a natural interface for specifying robot behavior using pretrained visual and language representations or vision-language-action models trained on robot demonstrations~\citep{gadre2022cowspasturebaselinesbenchmarks, hirose2024lelanlearninglanguageconditionednavigation, abc2026, black2026pi0visionlanguageactionflowmodel, kimOpenVLAOpenSourceVisionLanguageAction2024, renz2025simlingovisiononlyclosedloopautonomous, fu2025orionholisticendtoendautonomous, yang2026drivemoemixtureofexpertsvisionlanguageactionmodel, ling2026bluebetterlanguageuse}. These policies borrow the strong perceptual and semantic priors learned during internet-scale pretraining, can be flexibly steered with language prompts, and can generalize across a range of robotic tasks. Hierarchical robot policies~\citep{intelligence$p_05$VisionLanguageActionModel2025, gao2026steervlasteeringvisionlanguageactionmodels, Chen26-steerable-policies, fang2026molmoact2actionreasoningmodels} decompose task execution into an intermediate reasoning and action prediction step. A high-level policy, often an off-the-shelf or fine-tuned VLM, predicts subtask commands used to condition a low-level policy that predicts actions. Prior work has found this decoupling to be advantageous: the low-level policy, which accepts short-horizon commands as input, can focus entirely on execution and control, while the high-level policy handles long-horizon planning and translating this plan into commands.

While these policies have strong capabilities, they are generally trained with large amounts of pre-collected language-labeled robot demonstrations and are therefore limited by their pre-training distributions. With \MethodName, we build on the subtask interface and devise a method for improving the high-level policy from autonomous experience. A VLM coach observes the policy's behavior \textit{with the benefit of hindsight} and can revise the subtask commands the high-level policy originally predicted. These corrected subtasks are then used as training targets for the high-level policy, autonomously adapting the policy by leveraging its existing hierarchy. Once these corrected subtasks have been instilled into the high-level policy's distribution, \CriticName can leverage a VLM's powerful semantic priors to evaluate the quality of proposed actions. Through best-of-$N$ rejection sampling, \CriticName selects the helpful behaviors introduced by \MethodName for execution at test-time.

\textbf{Autonomous improvement for large models.}
Improving large models with online interaction has become increasingly important to close the gap between pre-training and real-world deployment. In the realm of LLMs, several RL methods~\citep{schulman2017proximalpolicyoptimizationalgorithms, shao2024deepseekmathpushinglimitsmathematical, ouyang2022traininglanguagemodelsfollow} have been developed to address this gap, improving the policy with preference or reward signals. Other works explore ``self-refinement''~\citep{madaan2023selfrefineiterativerefinementselffeedback, cheng2024visionlanguagemodelsselfimprovereasoning, zhang2025criticvvlmcriticshelp}, which uses the same model or a separate critic model to provide feedback on model outputs and iteratively refine them using the in-context learning capabilities of these models. However, both RL and self-refinement methods often make refinements on each model output (rather than over multiple turns) and struggle with improving long-horizon behaviors. In this area, the work most similar to ours is GUI-reflection~\citep{wu2025guireflectionempoweringmultimodalgui}, which takes self-refinement a step further by fine-tuning the policy on the corrected actions. However, this method only corrects actions where a failure actually occurred (e.g., the policy clicked on the wrong button). Therefore, mistakes early on that may have led to failure later will not be corrected since those mistakes did not immediately cause the failure. In robotics, addressing early mistakes or risky behaviors is especially important since failure can be irreversible. \MethodName is designed to address this kind of credit assignment problem through hindsight reflection. As a result, we can refine the \emph{strategy} used by the policy, not just step-level behavior.

\textbf{Autonomous improvement for robot policies.}
In the robotics domain, autonomous improvement that integrates prior knowledge has been approached in several ways. Many reinforcement learning methods~\citep{rowe2025poutinevisionlanguagetrajectorypretrainingreinforcement, zhou2025autovlavisionlanguageactionmodelendtoend, intelligence2025pi06vlalearnsexperience, zheng2026drivemadrivingvisionlanguageactionmodels, wagenmaker2025steering} start with strong pre-trained policies, most often trained with behavioral cloning, and then use several rounds of RL to improve the policy on a specific task. Some works additionally employ a VLM critic~\citep{lim2026robotsinnercriticselfrefinement,guan2024tasksuccessenoughinvestigating, chen2026topreward}, either off-the-shelf or with fine-tuning. While a powerful critic can supply external knowledge to the learning process, it still compresses this knowledge into a scalar value to score actions and, moreover, can only provide signal on the actions that the base policy can generate.

Other work aims to integrate human knowledge with iterative interventions and finetuning~\citep{liang2024learninglearnfasterhuman, shi2024yell, qi2026selfrefiningvisionlanguagemodel}. Yell at Your Robot~\citep{shi2024yell} deploys a hierarchical policy and uses human intervention to correct the high-level subtask, rolling out the corrected action on-the-fly. Then, the policy is fine-tuned on these corrections, distilling the desired behavior into the policy. ARMOR~\citep{qi2026selfrefiningvisionlanguagemodel} and PHOENIX~\citep{Xia_2025_CVPR} use a mixture of offline and online correction data labeled by humans to learn failure detection and corrections. Alternatively, in-context learning~\citep{fu2024icrt} has been explored as a way to directly integrate human demonstrations without training. \MethodName and \CriticName achieve autonomous improvement without requiring human labeling or intervention. As a result, we can provide dense, natural language feedback on robot policy rollouts in a uniquely scalable fashion.

%% file: text/03-method.tex
\begin{figure}
    \centering
    \includegraphics[width=\linewidth]{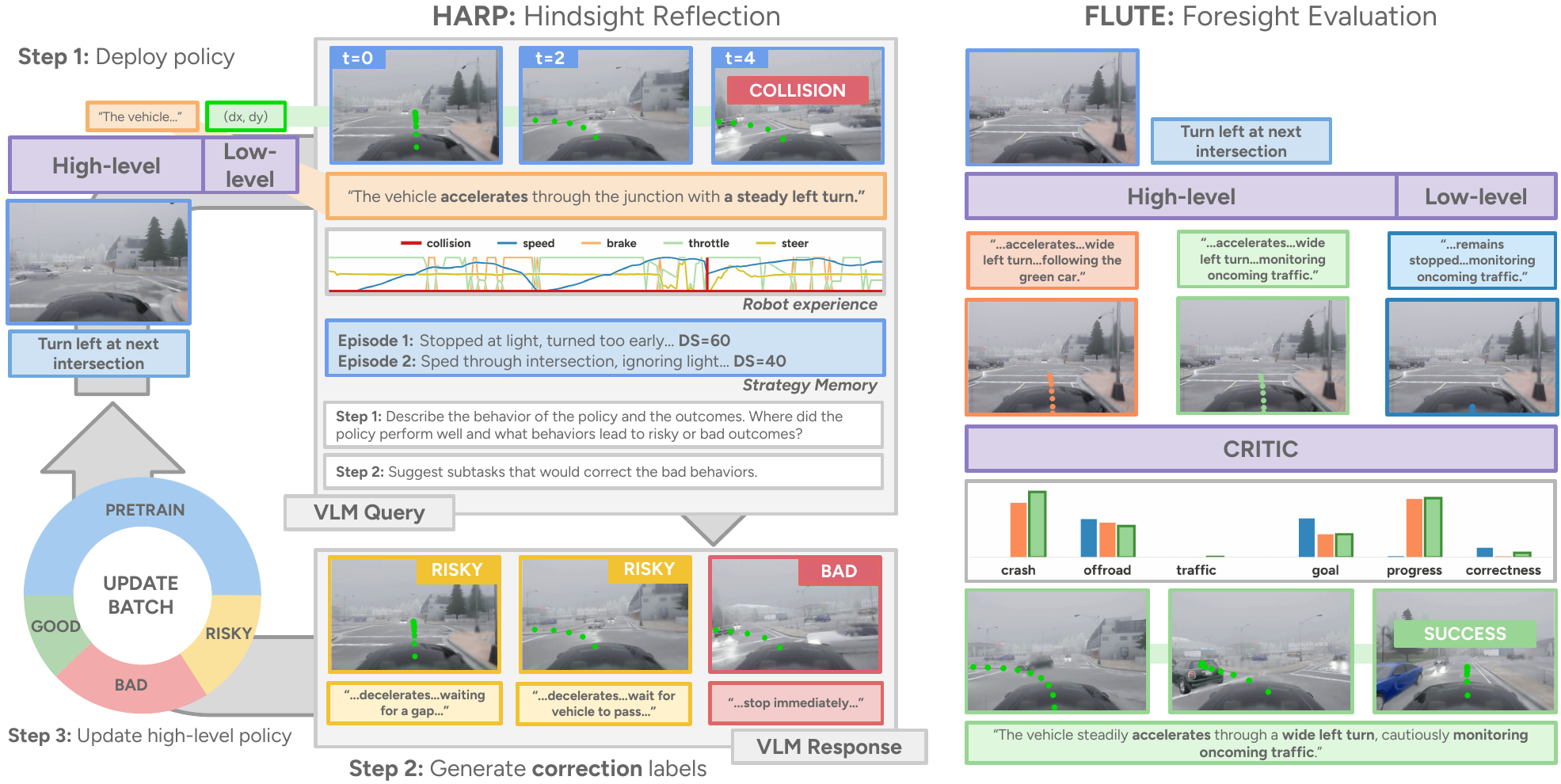}
    \caption{\textbf{\MethodName uses hindsight reflection to autonomously improve policies. \CriticName selects suitable actions at test-time.} We deploy the policy to be improved, collecting experience. Then, we generate correction labels for risky or bad behaviors. The high-level policy is updated on these corrected samples, in addition to samples from pretraining and good behaviors from interaction. We iteratively deploy this updated policy to collect new experience, and repeat the process. At test-time, we deploy policies fine-tuned with \MethodName with \CriticName, which uses a VLM critic to perform best-of-$N$ sampling and ensure that low-level actions align with high-level intent.}
    \label{fig:method}
    \vspace{-0.4cm}
\end{figure}
\section{Leveraging VLM priors to drive autonomous improvement}
\label{sec:approach}
Our goal is to autonomously adapt a pretrained robot policy to improve its performance in a target scenario through repeated interaction. At time $t$, the policy receives an observation $\bo_t$ and an externally provided task instruction $\lhl_t$. This instruction typically remains fixed during a task but may change as execution progresses, as with routing commands in autonomous driving. Following prior work~\citep{intelligence$p_05$VisionLanguageActionModel2025, Chen26-steerable-policies, gao2026steervlasteeringvisionlanguageactionmodels}, we consider a hierarchical policy consisting of a high-level policy and a language-conditioned low-level policy:
\[
    \lst_t \sim \pi^{hl}_{\theta}(\cdot \mid \bo_t, \lhl_t),
    \qquad
    \ba_t \sim \pi^{ll}_{\phi}(\cdot \mid \bo_t, \lst_t).
\]
The high-level policy handles common-sense reasoning, planning, and unexpected events that require semantic understanding of images and language. It then outputs a low-level language command $\lst_t$ that guides the low-level policy's selection of appropriate grounded actions $\ba_t$. We assume that the low-level policy can reliably execute the types of subtask commands it was trained to follow, which the high-level policy was correspondingly trained to produce.

During interaction, we collect $\mathcal{D}^{\mathrm{exp}}$, consisting of the robot's observations, task instructions, predicted subtasks, and executed actions. From this experience, our objective is to construct a dataset
\[
    \mathcal{D}^{\text{\MethodName}}
    = \{(\bo_i, \lhl_i, \tilde{\lst}_i)\}_{i=1}^{N},
\]
where each example corresponds to a decision made by the policy during interaction, and $\tilde{\lst}_i$ is either a corrected subtask or a retained original command. Our objective is then to improve the high-level policy by generating this dataset and incrementally updating $\pi^{hl}_{\theta}(\lst \mid \bo, \lhl)$ through supervised fine-tuning, with the goal of improving task performance on subsequent rollouts. At test-time, our objective is to sample from this fine-tuned policy, with subtasks $\lst_i$ from $\pi^{hl}_{\theta}(\tilde{\lst} \mid \bo, \lhl)$ and actions $\ba_i$ from $\pi^{ll}_{\phi}(\ba \mid \bo, \tilde{\lst})$ to obtain $N$ language-action candidates $c_i:={(\mathbf{a_t},{\ell^{ll}_t})_i}$, $i \in \{1, \ldots, N\}$. We then aim to evaluate each candidate, selecting the most promising candidate to execute. In the following section, we describe how we generate data with hindsight reflection to fine-tune policies and how we evaluate language-action candidates. 

\subsection{Improving policies with hindsight reflection and foresight evaluation}

We leverage VLMs to facilitate policy improvement on two complementary fronts: hindsight reflection on the policy's interactions with the environment and foresight evaluation of several subtask-action candidates. We first describe \MethodName, which takes robot experience and produces relabeled subtasks for risky or bad behaviors from a hierarchical policy using the prior knowledge of VLMs. We use this relabeled experience to fine-tune the high-level policy, inducing new, more effective behaviors and strengthening good behaviors already present in the policy. We then describe \CriticName, which uses a VLM critic to inject prior knowledge at test-time to select between the high-level policy's outputs by scoring candidates on their possible future outcomes. In combination, \MethodName and \CriticName are highly complementary: \MethodName can change the high-level policy's output distribution, but cannot verify how the low-level policy will respond at test-time, whereas \CriticName is limited by the high-level policy's output distribution but can evaluate its outputs. 

\textbf{Hindsight reflection.} To obtain the correction labels, $\mathcal{D}^{\text{\MethodName}}$, we must first determine where the policy needs to improve. The policy is deployed in the target scenario, collecting experience $\mathcal{D}^{\mathrm{exp}}$ that demonstrates its current behavior. As shown in~\cref{fig:method}, the image observations collected by the policy are compiled into a video clip, while the policy inputs and outputs over the window are saved and compiled into a sequence of timestamped metadata. We provide this information to an off-the-shelf VLM, which we use as the source of prior knowledge to reflect on the policy's behavior.

The VLM is first asked to summarize and describe the behavior of the policy at the granularity of each action chunk. It outputs a JSON object that labels each chunk as good, bad, causally bad (could lead to bad behavior) or as having no strong signal, and provides a short description of why that label was given. As shown in~\cref{fig:method}, a vehicle might start making a turn which won't directly lead to a bad outcome but may just be risky. Alternatively, once the vehicle has already progressed through the turn, it is immediately clear a collision will occur. Then, the VLM is queried to provide an appropriate correction to the ``bad'' chunks, in the form of a subtask command, $\tilde{\lst_t}$, that \emph{should} have been used to condition the low-level policy. To restrict these corrections to be executable by the low-level policy, we provide examples of in-distribution subtask commands, which guide the VLM to select reasonable subtasks. As a result, we have a dataset $\mathcal{D}^{\text{\MethodName}} = \mathcal{D}^{\text{corrected}} \cup \mathcal{D}^{\text{correct}}$ where $x^{\text{corrected}}_i = (\bo_i, \lhl_i, \tilde{\lst}_i) \in \mathcal{D}^{\text{corrected}}$, with relabeled subtasks, and $x^{\text{correct}}_j = (\bo_j, \lhl_j, \lst_j) \in \mathcal{D}^{\text{correct}}$, which retains the originally predicted subtasks. While these labels give chunk-level corrections, they need to be unified by a \emph{strategy}. For example, as shown in~\cref{fig:method}, a vehicle turning at an intersection may originally speed up to get through a narrow gap, while a less risky strategy would be to wait for a larger gap and edge more cautiously into the turn. Therefore, we also keep a high-level memory of the strategy employed in each episode, summarized as a description of the strategy and the driving score. This memory is provided in the prompt at each call to the VLM for feedback, providing a high-level signal of what strategies have been tried and how they played out. 

\textbf{Updating the high-level policy.} 
With this set of samples, we now have a dataset that can be used to perform supervised fine-tuning of the high-level policy, $\pi^{hl}$. However, rather than na\"ively updating the policy on batches of samples from $\mathcal{D}^{\text{\MethodName}}$ alone, we use samples generated from experience as well as the original policy pre-training dataset, $\mathcal{D}^{\mathrm{pretrain}}$. Specifically, we upweight corrective samples by a weight $w_{\mathrm{corrected}}$, as this provides a stronger signal for improving the policy, and weight the other sample pools accordingly. Therefore, the final training mixture is
$$ \mathcal{D}^{\mathrm{train}}
    = w_{\mathrm{corrected}}\,\mathcal{U}(\mathcal{D}^{\mathrm{corrected}})
     + w_{\mathrm{correct}}\,\mathcal{U}(\mathcal{D}^{\mathrm{correct}})
     + w_{\mathrm{pretrain}}\,\mathcal{U}(\mathcal{D}^{\mathrm{pretrain}})
    \label{eq:training-mixture} \\
$$
Additionally, we add a small KL penalty to prevent excessive drift from the original policy, $\pi^{hl}_{\theta_0}$. The final objective for finetuning is then
\begin{align*}
\centering
    \mathcal{L}_{\mathrm{SFT}}(\theta)
    &= -\mathbb{E}_{(\bo,\lhl,\tilde{\lst})\sim \mathcal{D}^{\mathrm{train}}}
    \left[
        \log \pi^{hl}_{\theta}
        (\tilde{\lst}\mid\bo,\lhl)
    \right]\\
    \mathcal{L}(\theta)
    &= \mathcal{L}_{\mathrm{SFT}}(\theta)
    + \beta\,
    \mathbb{E}_{(\bo,\lhl)\sim \mathcal{D}^{\mathrm{train}}}
    \left[
        D_{\mathrm{KL}}\!\left(
            \pi^{hl}_{\theta}(\cdot\mid\bo,\lhl)
            \,\Vert\,
            \pi^{hl}_{\theta_0}(\cdot\mid\bo,\lhl)
        \right)
    \right]
\end{align*}

\textbf{Foresight evaluation.} By fine-tuning the policy with hindsight reflection, we instill it with the ability to generate subtasks that adjust the strategy of the policy towards better behaviors. However, even if the behavior is now included in the high-level policy's output distribution, there is no mechanism to ensure the correct behavior is selected at test-time; we must rely on the high-level policy to predict consistent subtasks. Therefore, we introduce \CriticName, which exploits the generator-verifier gap common to VLMs~\citep{DBLP:journals/corr/abs-2110-14168} to better leverage prior knowledge at test-time. Specifically, \CriticName is a best-of-$N$ method that leverages a VLM critic to evaluate several language-action candidates $c_i$, consisting of the subtasks sampled from the high-level policy and the corresponding actions predicted by the low-level policy. 

For each candidate, the critic is given the policy's current test-time observations ($\mathbf{o_t}$, $\ell_t$) together with a visual projection of the action onto the current visual observation. As shown in~\cref{fig:method}, we prompt the VLM to independently predict six criteria: expected progress along the route, alignment with $\ell_t$, correctness of the proposed action, and whether the proposed action will lead to a collision, a traffic violation, or an off-road violation. For each candidate and criterion, we provide a prompt that grounds the decision in domain-specific knowledge. For each binary criterion, the VLM is prompted to answer \texttt{True} or \texttt{False}, and we convert the corresponding next-token logits into an approximate probability. Expected progress is similarly computed from the normalized logits over discrete route-advancement choices.
We utilize a linear combination of these scores to obtain a reward, and select the maximum-reward option within a safe set:
\[
c^*
=
\arg\max_{c_i \in \mathcal{C}_{\mathrm{safe}}}
r(c_i),
\]
where $\mathcal{C}_{\mathrm{safe}}$ denotes the set of candidates with risk probabilities each below a set threshold. If all candidates exceed the safety threshold, we select the candidate with the lowest weighted risk. Full details of this calculation, prompts, and example visual observations are provided in~\cref{app:critic}.

\subsection{Implementation}

\textbf{Autonomous driving implementation.} 
To implement \MethodName and \CriticName for autonomous driving, we adjust our prompts to include some domain-specific guidance that is general across driving tasks.
For \MethodName, we additionally provide examples of the kinds of subtasks that the high-level has been trained to produce and the low-level has been trained to follow, allowing the subtask corrections to be grounded in the support of the policies. The hindsight reflection step has access to the speed of the vehicle, the control inputs, brake, steer, and throttle, and where collisions occurred. We implement \MethodName with Gemini-3.7-Flash~\citep{googledeepmind2026gemini37flash} and \CriticName with Qwen3.8-27B~\citep{qwen38}. Ablations of \CriticName's design decisions are detailed in ~\cref{app:critic_ablations}. The prompts used for both are provided in~\cref{app:hindsight-reflection-prompts,app:critic}. We include the inference latency breakdown for the base policies in~\cref{app:base_policies} and \CriticName in~\cref{app:critic}.

\textbf{Training schedule.}
\MethodName provides high-level supervision for the high-level policy, and therefore can be deployed in an online setting (e.g., the policy interacts and is updated at the same time) and in an offline setting (e.g., the policy goes through iterative rounds of fine-tuning). We choose to deploy \MethodName online, updating the policy for 10 gradient steps every 200 environment steps. More details on the hyperparameters used for training are provided in~\cref{app:hyperparameters}.

%% file: text/04a-setup.tex
\section{Experimental Results}

To evaluate \MethodName and \CriticName, we test how well they can improve autonomous driving policies in complex scenarios, both independently and in combination. Specifically, we aim to answer the following questions:

\begin{itemize}
    \setlength{\parskip}{0cm}
    \setlength{\itemsep}{0cm}
    \item[{\bf Q1}] Do \MethodName and \CriticName improve performance on challenging and out-of-distribution tasks?
    
    \item[{\bf Q2}] How do \MethodName and \CriticName compare to state-of-the-art behavioral cloning and autonomous improvement methods?

    \item[{\bf Q3}] What policy characteristics determine when \MethodName and \CriticName succeed?
    
\end{itemize}

\subsection{Experimental Setup}

\textbf{Challenging Bench2Drive and Fail2Drive benchmark subsets.} We select a subset of routes to evaluate \MethodName and \CriticName closed loop from the Bench2Drive~\citep{jia2024bench2drivemultiabilitybenchmarkingclosedloop} and Fail2Drive~\citep{gerstenecker2026fail2drivebenchmarkingclosedloopdriving} benchmarks. Bench2Drive evaluates driving abilities in challenging scenarios (e.g., navigating around construction zones) and Fail2Drive evaluates performance in out-of-distribution driving scenarios (e.g., yielding to crossing animals), unseen in pre-training. We target especially challenging routes for prior behavior cloning baselines, including BLUE~\citep{ling2026bluebetterlanguageuse}, ORION~\citep{fu2025orionholisticendtoendautonomous}, DriveMoE~\citep{yang2026drivemoemixtureofexpertsvisionlanguageactionmodel}, SteerVLA~\citep{gao2026steervlasteeringvisionlanguageactionmodels}, and SimLingo~\citep{renz2025simlingovisiononlyclosedloopautonomous}. We evaluate these methods on the Bench2Drive and Fail2Drive benchmarks using the benchmarks' original metric, the driving score (DS), which combines collision avoidance, traffic-rule following, and progress along the route into a weighted score. We identify routes where all behavior cloning methods struggle, that is where their average score is minimized across the methods. We also exclude routes where SteerVLA gets a driving score of 100, so that the subsets are not biased towards the capability of SteerVLA. As there are several variations of the same kind of route (for example, \texttt{signalized-junction-left-turn-001}, \texttt{signalized-junction-left-turn-002} and so on), we select the lowest scoring route of this set to include in the subset. We select 16 routes in total from each benchmark, which are listed, along with additional details in~\cref{app:benchmarks}.

We independently fine-tune policies with \MethodName on each route in the subset, aiming to understand how much we can improve the policy on that particular task. We run the simulator at 20 Hz and collect image observations at a resolution of $1024 \times 512$. For each online method, we allow for a budget of 10k environment steps, or about 8 minutes of simulated interaction. If the policy achieves 3 episodes with 100 driving score in a row, we assume the policy has solved the task and finish training early. We then evaluate the policy over 3 evaluation episodes. The raw results are included in~\cref{app:results}.

\textbf{Base policies.} To evaluate \MethodName and \CriticName on these subsets, we choose a strong base policy, as we'd like to explore the maximum possible performance \MethodName and \CriticName can enable. Therefore, we evaluate 3 policies on the Bench2Drive and Fail2Drive subsets, and choose the policy with the best baseline performance for our main experiments. We use three policies trained on the SimLingo~\citep{renz2025simlingovisiononlyclosedloopautonomous} dataset with subtasks generated by the refinement pipeline from SteerVLA~\citep{gao2026steervlasteeringvisionlanguageactionmodels}. More information on the dataset is provided in~\cref{app:base_policies}. The first policy, which we call SteerVLA, adapts an existing autonomous driving policy with an explicitly hierarchical architecture separated into a high-level policy and low-level policy, both fine-tuned from InternVL2-1B~\citep{chen2024internvl}. This policy achieves state-of-the-art performance on both the Bench2Drive and Fail2Drive benchmarks. The second policy, which we call \piad, is fine-tuned from the $\pi_{0.5}$~\citep{intelligence$p_05$VisionLanguageActionModel2025} model, which uses a PaliGemma-3B~\citep{beyer2024paligemmaversatile3bvlm} VLM backbone and a flow matching action expert~\citep{intelligence2025pi06vlalearnsexperience}. The third policy, which we call \piadsteervla, uses the SteerVLA high-level policy and the \piad low-level policy, allowing us to disentangle the high-level and low-level policy performance. 

We find that \piadsteervla has the strongest base performance across three seeds, and therefore use it in our experiments in~\cref{sec:main-results} and~\cref{sec:prior-methods}. However, we also apply \MethodName to the other two policies to explore what policy characteristics are conducive to improvement with \MethodName in~\cref{sec:policy-characterization}.

We provide extended results and additional experiments exploring \textit{behavior retention}, or how well policies fine-tuned on a single-route retain their performance on the other routes, and \textit{generalization}, or how well policies trained on labels pooled across several routes perform on unseen routes, in~\cref{app:gen-retention}.

\textbf{Baselines.} We compare the performance of \MethodName and \CriticName to several behavioral cloning policies:  SimLingo~\citep{renz2025simlingovisiononlyclosedloopautonomous}, a chain-of-thought policy trained with counterfactual data to improve generalization, SteerVLA~\citep{gao2026steervlasteeringvisionlanguageactionmodels}, a hierarchical policy that uses a fine-grained language interface between a high-level and low-level policy, ORION~\citep{fu2025orionholisticendtoendautonomous}, a modular approach that uses long-term history to improve planning, DriveMoE~\citep{yang2026drivemoemixtureofexpertsvisionlanguageactionmodel}, a mixture-of-experts method that combines a scene understanding expert and skill expert, and BLUE~\citep{ling2026bluebetterlanguageuse}, a VLA policy that selectively predicts subtasks rather than predicting language at every step. This set allows us to observe the improvement we can achieve over behavior cloning alone.

We also compare to autonomous improvement methods: residual RL~\citep{johannink2018residualreinforcementlearningrobot} and YAY Robot~\citep{shi2024yell}. For residual RL (detailed in \cref{app:residual_rl}), we directly optimize a dense environment reward. For our implementation of YAY Robot, we modify the original framework by replacing the human-in-the-loop with a VLM to act as an automated foresight-intervention mechanism (detailed in \cref{app:yay_robot}). We provide the VLM with a prompt very similar to the one given to \MethodName, asking it to determine if a mistake is imminent and to intervene with a correction if so. The high-level policy is then trained on these corrections, which allows us to isolate and determine the specific benefit of \emph{hindsight} in \MethodName. With these baselines, we observe how conventional reward-based learning compares to the rich feedback we achieve with \MethodName and \CriticName. We perform these experiments with the \piadsteervla policy and provide the full results in~\cref{app:results}.

%% file: text/04b-results.tex
\subsection{Improving policies on challenging and unseen driving scenarios}
\label{sec:main-results}

\begin{figure}[t]
    \centering
    \begin{subfigure}[t]{0.44\linewidth}
        \centering
        \includegraphics[width=\linewidth]{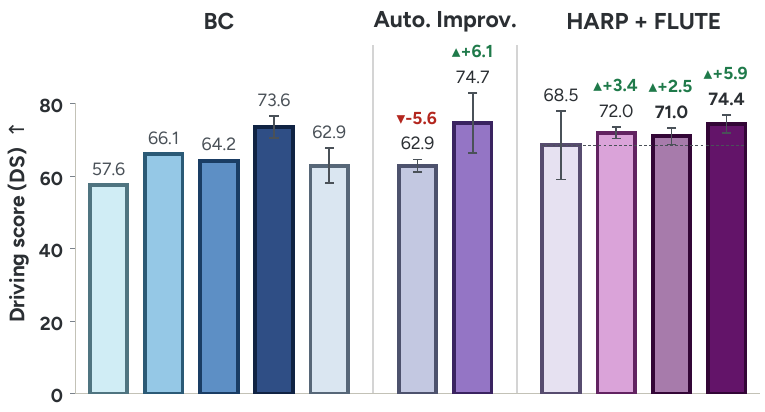}
        \caption{Performance on the Bench2Drive subset.}
        \label{fig:bench2drive-overall}
    \end{subfigure}
    \hfill
    \begin{subfigure}[t]{0.54\linewidth}
        \centering
        \includegraphics[width=\linewidth]{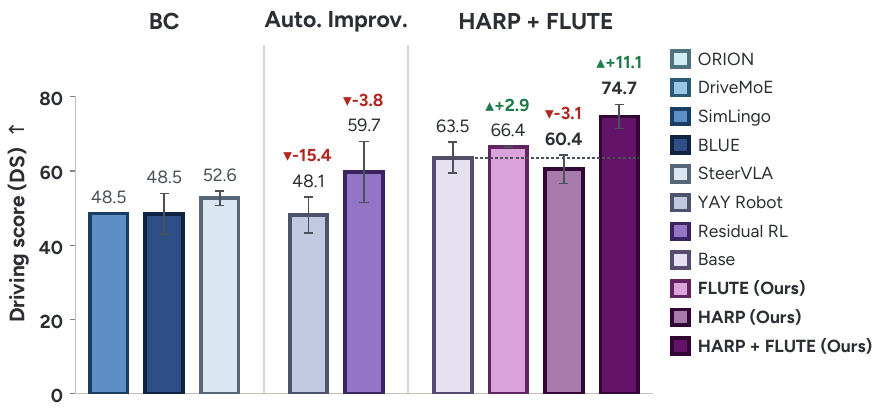}
        \caption{Performance on the Fail2Drive subset.}
        \label{fig:fail2drive-overall}
    \end{subfigure}
    \vspace{-0.2 cm}
    \caption{\textbf{Benchmark performance of \MethodName and \CriticName.} On the selected Bench2Drive and Fail2Drive subsets, HARP + FLUTE improves the hybrid base policy’s mean driving score by 5.86 and 11.12 points, respectively, corresponding to relative gains of 8.5\% and 17.5\%. Error bars measure standard deviation over seeds.}
    \label{fig:main-results-overall}
\end{figure}

\begin{figure}[t]
    \centering
    \begin{subfigure}[t]{0.48\linewidth}
        \centering
        \includegraphics[width=\linewidth]{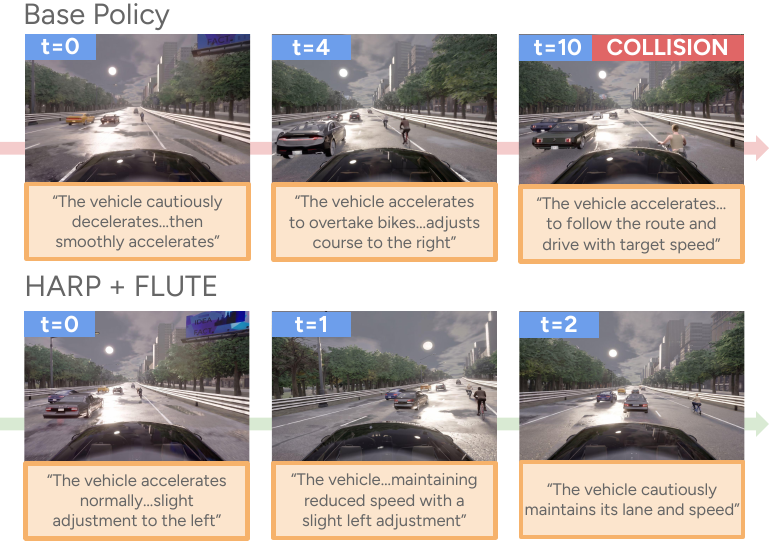}
        \caption{With \MethodName and \CriticName, the policy changes lanes to avoid the cyclists alongside the lane, while the base policy crashes into a cyclist.}
        \label{fig:bench2drive-rollout}
    \end{subfigure}
    \hfill
    \begin{subfigure}[t]{0.48\linewidth}
        \centering
        \includegraphics[width=\linewidth]{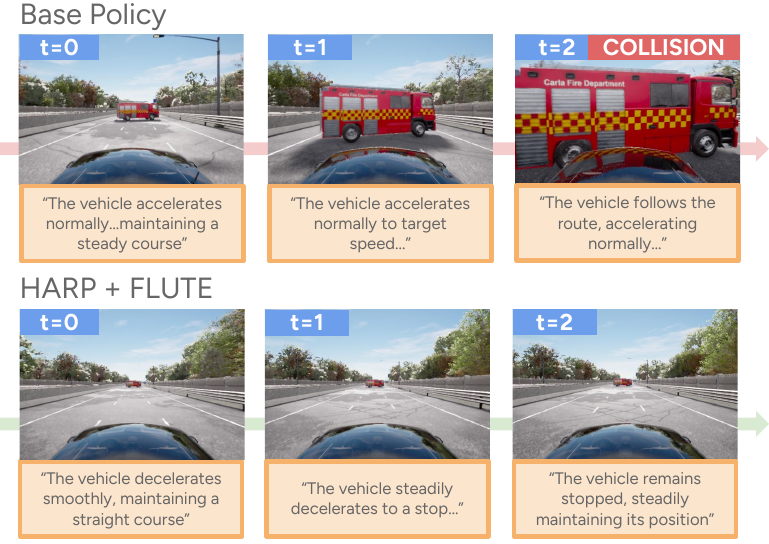}
        \caption{With HARP and FLUTE, the policy decelerates and stops before the emergency vehicle, while the base policy accelerates and collides.}
        \label{fig:fail2drive-rollout}
    \end{subfigure}
    \vspace{-0.2cm}
    \caption{\textbf{Example rollouts with \MethodName and \CriticName.} We show examples of \MethodName and \CriticName with the \piadsteervla policy deployed on the \texttt{hazard-at-side-lane} route from the Bench2Drive benchmark (left) and the \texttt{generalization-fully-blocked} route from the Fail2Drive benchmark (right).}
    \label{fig:rollouts}
    \vspace{-0.5cm}
\end{figure}

Towards answering Q1, we first look at the improvements that \MethodName and \CriticName can achieve on the strongest base policy, \piadsteervla, on the Bench2Drive and Fail2Drive subsets. 

As shown in~\cref{fig:main-results-overall}, \MethodName alone improves \piadsteervla by 2.5 driving score points on Bench2Drive but decreases performance by 3.1 driving score points on Fail2Drive. While \MethodName by itself does improve the high-level policy by allowing it to predict the correct subtasks for the low-level policy, a key failure mode is when the low-level policy fails to follow these commands. On the Bench2Drive subset, the low-level policy follows commands well, while in the Fail2Drive setting, the low-level policy is less steerable, which may be a result of the scenarios in Fail2Drive being more out-of-distribution relative to the pretraining set for the high- and low-level policies. As \MethodName reflects on experience in hindsight and does not observe how the low-level policy will respond to the corrected subtasks, there can be a mismatch in expected and actual behavior if the low-level policy is not highly steerable. 

\CriticName alone improves performance by 3.43 and 2.87 driving score points on Bench2Drive and Fail2Drive, respectively. In contrast to \MethodName, \CriticName by itself \emph{cannot} introduce new behaviors into the policy, but can use the projected actions onto the observation to verify the behavior of several candidates from the low-level policy, therefore selecting the most appropriate candidate while improving the language-action alignment.

However, the largest gains come from combining \MethodName and \CriticName, which results in a 5.86 and 11.12 driving score point gain on each subset. \MethodName is critical in far out-of-distribution tasks such as those in the Fail2Drive benchmark. In these cases, the correct behaviors are not in the distribution of the base policy; by utilizing VLM common-sense reasoning to introduce additional reasonable modes for the high-level policy, we are able to produce better actions for \CriticName to select. For example,~\cref{fig:fail2drive-rollout} depicts a completely out-of-distribution scenario where the vehicle must stop before an emergency vehicle blocking the road. The policy's base distribution only produces accelerating behavior, leading to a collision. \MethodName reviews the actions leading to the base policy's collision, and introduces additional stopping and decelerating modes to the base policy's distribution. At test-time, \CriticName leverages a VLM's strong visual and semantic reasoning abilities to identify the high collision risk associated with continuing within the lane, leading \CriticName to select a stop as the correct action.

Therefore, \MethodName and \CriticName are highly complementary to each other, and result in positive average improvements. Including the 95\% confidence interval, these gains are +5.86 [-5.35, +17.06] and +11.12 [-1.08, +23.33] across routes on the Bench2Drive and Fail2Drive subsets, respectively.

\subsection{Comparing \MethodName to prior methods}
\label{sec:prior-methods}

Towards answering Q2, we compare \MethodName to behavioral cloning and autonomous improvement baselines. With \MethodName and \CriticName applied to the \piadsteervla policy, we outperform the strongest BC baseline, BLUE~\citep{ling2026bluebetterlanguageuse}, on Bench2Drive by 0.77 points, and outperform the best prior method, SteerVLA, by 22.0 points on Fail2Drive. On the Bench2Drive routes, the numerical margin is smaller as these kind of routes are generally represented in the training data, and therefore, \MethodName and \CriticName are largely refining the policy, not introducing new behaviors. We see an especially large gap on Fail2Drive as \MethodName and \CriticName are able to leverage prior general-purpose knowledge from VLMs to help the policy generalize to unseen scenes, demonstrating the benefit of learning from interaction and the effectiveness of \MethodName. 

As shown in~\cref{fig:bench2drive-overall}, the combined method applied to \piadsteervla performs slightly worse than the reinforcement learning method, residual RL, by 0.3 points, though residual RL has high variance across seeds. Residual RL can perform well on Bench2Drive routes that require fine-grained adjustments. For example, on the signalized junction routes, the agent must turn between oncoming vehicles. These routes both provide a strong reward signal, as incorrect timing will result in a collision, and rely on small adjustments to the waypoints to decide when to turn.  However, on Fail2Drive routes, as shown in~\cref{fig:fail2drive-overall}, \MethodName and \CriticName outperform residual RL by 15 points, demonstrating how residual RL is inherently limited by the behavior of the low-level policy. Additionally, residual RL requires editing the actions of the VLA policy, and as a result the actions look less natural and more jittery than methods where the low-level policy is frozen.

\MethodName and \CriticName outperform the iterative fine-tuning method, YAY Robot, on the Bench2Drive subset, both independently, by 8.1 and 9.0 points respectively, and in combination, by 11.5 points. While YAY Robot also leverages the prior knowledge of VLMs to suggest corrections to the high-level policy's output and uses the same finetuning process as \MethodName, it cannot review the rollout of the policy in hindsight and must \emph{predict} whether the subtask will lead to the desired outcome. Therefore, YAY Robot cannot ground corrections in the actual outcome of the policy, or adjust policy's \emph{strategy}, as \MethodName can. The advantage of hindsight reflection is even more pronounced on the Fail2Drive subset, where \MethodName and \CriticName outperform YAY Robot by 26.5 points, and YAY Robot makes the base policy suffer a large degradation in performance.

\subsection{Characterizing policy improvement with \MethodName and \CriticName}
\label{sec:policy-characterization}

\begin{figure}[t]
    \centering
    \begin{subfigure}[t]{0.35\linewidth}
        \centering
        \includegraphics[width=\linewidth]{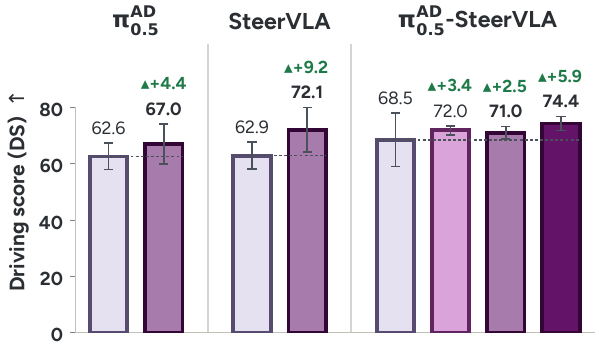}
        \caption{Performance on the Bench2Drive subset.}
        \label{fig:mixed-methods-b2d}
    \end{subfigure}
    \hspace{0.04\linewidth}
    \begin{subfigure}[t]{0.5\linewidth}
        \centering
        \includegraphics[width=\linewidth]{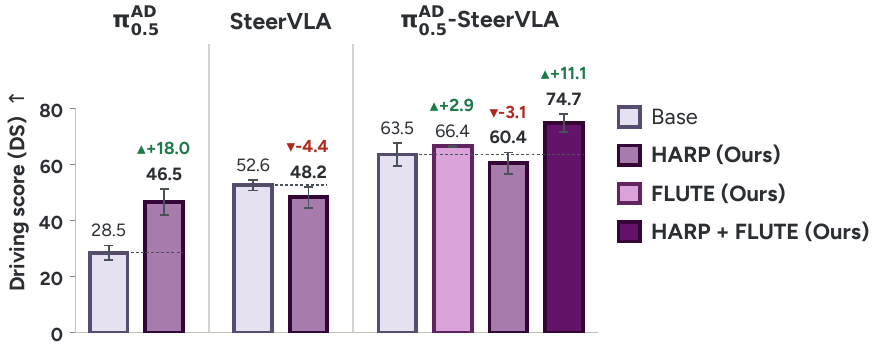}
        \caption{Performance on the Fail2Drive subset.}
        \label{fig:mixed-methods-f2d}
    \end{subfigure}
    \caption{\textbf{Comparison of improvements with \MethodName across different policies.} \MethodName improves over base performance for all policies on the Bench2Drive subset. On the Fail2Drive subset, SteerVLA and \piadsteervla experience small performance regressions with \MethodName alone. Utilized in tandem on Fail2Drive, \MethodName and \CriticName together improve the hybrid base policy’s driving score by 11.12 points. Error bars measure standard deviation over seeds.}
    \label{fig:policy-comparison}
    \vspace{-0.2cm}
\end{figure}

Towards answering Q3, we use \MethodName and \CriticName to iteratively improve the SteerVLA and \piad policies. \MethodName relies on two aspects of the capabilities of the base policy. First, the initial capability of the high-level policy serves as the starting point for improvement with \MethodName. Second, the steerability of the low-level policy determines how well the updates to the high-level policy translate to downstream changes in the policy's behavior. Therefore, we investigate the SteerVLA, \piad, and \piadsteervla policies with respect to these characteristics and observe how they affect performance with \MethodName. 

\MethodName enables improvements for both the SteerVLA and \piad policies on the Bench2Drive subset. We qualitatively found that the SteerVLA high-level policy offered stronger high-level policy guidance than the \piad policy, which seemed to result in a larger improvement with SteerVLA. On Fail2Drive, \MethodName displays a large improvement over base \piad performance, but a small regression compared to base SteerVLA performance. We posit that this is due to the steerability of the low-level policy. While SteerVLA has stronger base performance and a more capable high-level policy, its low-level policy displays signs of overfitting to its training distribution, and thus struggles to follow corrected instructions in the out-of-distribution Fail2Drive benchmark. Meanwhile, \piad has weaker base performance, but is more steerable, thus displaying high gains in performance from \MethodName on both benchmark subsets.

%% file: text/05-discussion.tex
\section{Conclusion}
\label{sec:conclusion}

In this work, we proposed \MethodName, an autonomous improvement method for robot policies that leverages VLMs to perform hindsight reflection, and \CriticName, best-of-$N$ sampling with a novel VLM-based critic to perform test-time evaluation and selection of language-action candidates. We demonstrate that \MethodName and \CriticName are independently powerful methods for leveraging the prior knowledge of VLMs in the autonomous improvement process and in test-time deployment. \MethodName utilizes the common-sense reasoning abilities of VLMs to reflect on policy rollouts in hindsight and provide semantic-level corrections to the behaviors of the policy, introducing new modes to the distribution of the high-level policy. \CriticName leverages a VLM's strong spatial and semantic reasoning abilities to identify likely consequences of the actions produced under the guidance of the high-level policy at test-time and selects appropriate language-action candidates to execute. In combination, \MethodName and \CriticName provide a framework for semantically guided policy improvement and show especially strong improvements on far out-of-distribution tasks, yielding relative gains of 8.5\% on Bench2Drive and 17.5\% on Fail2Drive. 

While \MethodName and \CriticName show strong policy improvements, several avenues remain for future work. In particular, \MethodName and \CriticName are currently limited by the steerability and action distribution of the low-level policy; a promising direction for future work could be to additionally provide fine-grained adjustments to the low-level policy's output through methods such as residual RL. Additionally, \CriticName's inference speed is too slow for real-time applications. However, we believe targeted optimization and less frequent queries, this inference speed can be improved. Overall, we believe that \MethodName and \CriticName provide a complementary framework for leveraging prior knowledge in \emph{hindsight} in the learning process and in \emph{foresight} to evaluate policy output candidates at test-time. 

%% file: text/06-ack.tex
\section{Acknowledgments}
\label{sec:ack}

We thank Vivek Myers and Bill Zheng for helpful discussions in the early stages of the project. We thank Google Cloud for providing TPU resources and credits. This research was supported by Volkswagen Group of America, Innovation and Engineering Center California, DCIST, and ARL W911NF-26-1-A332. We acknowledge the support of the Natural Sciences and Engineering Research Council of Canada (NSERC), [PGS D - 599302 - 2025]. Cette recherche a été financée par le Conseil de recherches en sciences naturelles et en génie du Canada (CRSNG), [PGS D - 599302 - 2025].
\newpage

\section{Contributions}

\textbf{Catherine Glossop} Project lead. Led project ideation, discussion, and paper writing. Catherine designed and implemented \MethodName, and ran the primary experiments with \MethodName. 

\noindent\textbf{Celine Tan} designed and implemented \CriticName and ran the primary experiments with \CriticName. Celine also performed early exploratory experiments that helped determine the direction of the paper. Celine contributed to the method, discussion, and appendices, as well as general edits to the entire paper.

\noindent\textbf{Surya Krishnapillai} implemented and iterated on the residual RL and YAY Robot baselines and ran their associated experiments. Surya contributed to the method, discussion, and appendices, as well as general edits to the entire paper.

\noindent\textbf{Kyle Stachowicz} provided guidance on the project direction and edited the paper.  

\noindent\textbf{Sergey Levine} advised the project, provided input on the method and experiments, and edited the paper.

%% file: text/07-appendix.tex
\appendix
\crefalias{section}{appendix}
\crefalias{subsection}{appendix}

\section{Fail2Drive and Bench2Drive benchmark subsets}
\label{app:benchmarks}

We compare 5 prior behavioral cloning baselines on these full benchmarks: BLUE~\citep{ling2026bluebetterlanguageuse}, SimLingo~\citep{renz2025simlingovisiononlyclosedloopautonomous},  ORION~\citep{fu2025orionholisticendtoendautonomous}, DriveMoE~\citep{yang2026drivemoemixtureofexpertsvisionlanguageactionmodel} and SteerVLA~\citep{gao2026steervlasteeringvisionlanguageactionmodels}, finding routes where all policies perform poorly. As we use SteerVLA as one of our base policies, we specifically exclude routes where it gets a driving score of 100, to avoid biasing towards the base policy performance. We then filter these routes to a diverse set (e.g., we keep one route that tests signalized right turns rather than all five) and those that do not require camera views beyond the front camera (e.g., we exclude routes that require yielding to an emergency vehicle approaching from behind), since, in these cases, the only way to improve the policy is to unrealistically memorize an unobservable yet critical event. We do this for Bench2Drive and Fail2Drive, selecting a subset of 16 routes from each. In~\cref{tab:base-b2d} and~\cref{tab:base-f2d}, we provide the per route scores of the various behavior cloning baselines as well as the base policies we use in our experiments. We include the full evaluation data for SteerVLA and \piad in the released repo. The other BC baselines have their seeds available through their original papers. 

\begin{table}[]
    \tiny
    \centering
    \renewcommand{\route}[1]{{\tiny\texttt{#1}}}
    \begin{tabular}{lcccccccc}
    \toprule
    Route & ORION & DriveMoE & SimLingo & BLUE & SteerVLA & \piad & \piadsteervla & Avg. \\
    \midrule
    \route{signalized-junction-left-turn-001}                & 18.02 & 26.92 & 23.15 & \textbf{70.33} & 60.00 & 49.03 & 39.35 & 40.97 \\
    \route{enter-actor-flow-004}                             & 60.00 & 60.00 & 60.00 & 56.00 & 52.00 & 51.33 & \textbf{73.43} & 58.97 \\
    \route{non-signalized-junction-right-turn-003}           & 25.35 & 60.00 & 36.00 & 59.17 & \textbf{86.67} & 78.67 & 66.33 & 58.88 \\
    \route{non-signalized-junction-left-turn-enter-flow-002} & 60.00 & 60.00 & 48.00 & \textbf{66.67} & 48.00 & 46.82 & 62.67 & 56.02 \\
    \route{signalized-junction-left-turn-enter-flow-001}     & 60.00 & 60.00 & 60.00 & \textbf{75.00} & 60.00 & 59.41 & 19.87 & 56.33 \\
    \route{non-signalized-junction-left-turn-001}            & 16.62 & 36.00 & \textbf{100.00} & 66.67 & 73.33 & 86.67 & \textbf{100.00} & 68.47 \\
    \route{signalized-junction-right-turn-004}               & \textbf{60.00} & \textbf{60.00} & \textbf{60.00} & \textbf{60.00} & \textbf{60.00} & 51.33 & \textbf{60.00} & 58.76 \\
    \route{pedestrian-crossing-004}                          & 69.49 & 50.00 & 80.00 & \textbf{96.67} & 80.00 & 66.67 & 66.67 & 72.79 \\
    \route{t\_-junction-002}                                 & 70.00 & 70.00 & 70.00 & 80.00 & 80.00 & \textbf{100.00} & 79.68 & 78.53 \\
    \route{crossing-bicycle-flow-004}                        & 39.96 & \textbf{100.00} & \textbf{100.00} & \textbf{100.00} & 40.27 & 60.18 & \textbf{100.00} & 77.20 \\
    \route{hazard-at-side-lane-002}                          & \textbf{100.00} & \textbf{100.00} & 60.00 & 86.67 & 52.00 & 78.67 & 55.93 & 76.18 \\
    \route{merger-into-slow-traffic-v2-005}                  & 60.00 & 97.30 & 6.40 & 51.95 & 45.50 & \textbf{100.00} & 63.67 & 60.69 \\
    \route{vehicle-turning-route-pedestrian-003}             & \textbf{100.00} & 17.49 & \textbf{100.00} & 89.33 & 78.67 & 24.98 & 78.67 & 69.88 \\
    \route{highway-exit-002}                                 & 47.93 & \textbf{100.00} & 60.00 & 80.10 & 75.87 & 31.17 & 77.88 & 67.56 \\
    \route{accident-two-ways-002}                            & 34.97 & 60.00 & \textbf{100.00} & 66.16 & 17.26 & 20.07 & 55.20 & 50.52 \\
    \route{interurban-actor-flow-004}                        & 99.08 & \textbf{100.00} & 64.35 & 73.23 & 96.63 & 97.24 & 97.24 & 89.68 \\
    \midrule
    Mean                                                     & 57.59 & 66.11 & 64.24 & \textbf{73.62} & 62.89 & 62.64 & 68.54 & 65.09 \\
    \bottomrule
    \end{tabular}
    \caption{Base performance of BC methods on Bench2Drive subset.}
    \label{tab:base-b2d}
\end{table}

\begin{table}[t]
\centering\small
\renewcommand{\route}[1]{{\tiny\texttt{#1}}}
\begin{tabular}{lcccccc}
\toprule
Route & SimLingo & BLUE & SteerVLA & \piad & \piadsteervla & Avg. \\
\midrule
\route{generalization-construction-permutations-1019} & 2.14 & 9.74 & 6.94 & 6.22 & \textbf{19.40} & 8.89 \\
\route{generalization-custom-obstacles-1020} & 1.85 & 7.52 & 10.41 & 14.73 & \textbf{18.50} & 10.60 \\
\route{generalization-pedestrians-on-road-1085} & 12.11 & 28.44 & 37.81 & 5.40 & \textbf{100.00} & 36.75 \\
\route{generalization-construction-pedestrian-1011} & 27.66 & 37.18 & 33.06 & 27.15 & \textbf{53.51} & 35.71 \\
\route{generalization-pedestrian-crowd-1069} & 38.00 & \textbf{50.14} & 41.68 & 9.46 & 23.44 & 32.54 \\
\route{generalization-custom-obstacles-1024} & \textbf{58.54} & 57.66 & 46.31 & 0.29 & 56.33 & 43.83 \\
\route{generalization-fully-blocked-1032} & 33.78 & 56.56 & \textbf{59.92} & 21.04 & 49.38 & 44.14 \\
\route{generalization-hard-brake-1036} & 59.59 & 45.14 & \textbf{76.15} & 1.68 & 47.20 & 45.95 \\
\route{generalization-pedestrian-other-blocker-1072} & 47.48 & 48.03 & 48.22 & \textbf{50.00} & \textbf{50.00} & 48.75 \\
\route{generalization-right-construction-1094} & 67.46 & 50.61 & 91.87 & 78.23 & \textbf{100.00} & 77.63 \\
\route{generalization-right-of-way-1056} & \textbf{100.00} & 60.00 & 65.27 & 36.00 & \textbf{100.00} & 72.25 \\
\route{generalization-image-on-object-1041} & \textbf{93.95} & 40.92 & 93.05 & 27.85 & 58.72 & 62.90 \\
\route{generalization-obscured-stop-1046} & \textbf{100.00} & 80.58 & 95.41 & 69.33 & \textbf{100.00} & 89.06 \\
\route{generalization-bad-parking-1004} & 58.03 & 52.53 & 45.78 & 30.00 & \textbf{100.00} & 57.27 \\
\route{generalization-animals-1076} & 10.56 & \textbf{77.44} & 24.99 & 58.10 & 75.00 & 49.22 \\
\route{generalization-wall-1097} & 65.00 & \textbf{73.17} & 65.00 & 20.01 & 65.00 & 57.64 \\
\midrule
Mean & 48.51 & 48.48 & 52.62 & 28.47 & \textbf{63.53} & 48.32 \\
\bottomrule
\end{tabular}
\caption{Base performance of BC methods on the Fail2Drive subset.}
\label{tab:base-f2d}
\end{table}

\subsection{Base Policies}
\label{app:base_policies}
We apply \MethodName and \CriticName to three different base policies. SteerVLA~\citep{gao2026steervlasteeringvisionlanguageactionmodels} is a hierarchical policy consisting of a high-level VLM that guides a low-level VLA, both fine-tuned from~\citep{chen2024internvl}, with a fine-grained meta-action interface, making it inherently compatible with \MethodName. The \piad policy is fine-tuned from $\pi_{0.5}$~\citep{intelligence$p_05$VisionLanguageActionModel2025}, and utilizes PaliGemma3B as its backbone with a language-conditioned flow-matching expert. \piad is trained using the same language labels as SteerVLA, making the two policies compatible; thus, we additionally utilize \piadsteervla, which uses the SteerVLA high-level policy to condition the \piad flow-matching action expert. 

All base policies are trained on the SimLingo~\citep{renz2025simlingovisiononlyclosedloopautonomous} dataset with language labels refined by the SteerVLA labeling pipeline. This consists of a set of 3.1 million samples collected at 4 Hz by deploying the PDM-Lite CARLA driving expert~\citep{sima2025drivelmdrivinggraphvisual} on a set of routes in CARLA Towns 1-10, 12, and 13, each with various driving scenarios (e.g., merging around an accident in the lane). None of the base policies are trained on data from the Fail2Drive scenarios. 

\Cref{tab:policy-inference-time} reports inference time per query for each policy. We also report the amortized time per simulator step, as we query the high-level policy every 6 steps and the low-level policy every 3 steps.

\begin{table}[htbp]
    \centering
    \small
    \begin{tabular}{lcc}
        \toprule
        \textbf{Model} & \textbf{ms/query} & \textbf{ms/simulator step} \\
        \midrule
        SteerVLA high-level & 1186 & 198 \\
        SteerVLA low-level & 144 & 48 \\
        \piad high-level & 329 & 55 \\
        \piad low-level & 76 & 25 \\
        \bottomrule
    \end{tabular}
    \caption{\textbf{Base policy inference times.}}
    \label{tab:policy-inference-time}
\end{table}

\begin{table}[h!]
    \centering
    \begin{tabular}{c|c|c}
        \textbf{Method} & \textbf{B2D DS} & \textbf{F2D DS}\\
        \hline
        SteerVLA & $91.20 \pm 0.91$ & $81.30 \pm 0.69$\\
        BLUE & $90.51 \pm 0.37$ & $79.77 \pm 0.71$\\
        SimLingo & 86.56 & 76.76\\
        ORION & 77.74 & \textemdash\\
        DriveMoE & 74.22 & \textemdash\\
        Base Policy & $73.76 \pm 0.59$ & $60.50 \pm 0.72$\\
    \end{tabular}
    \caption{\textbf{Full benchmark performance of SoTA BC methods and base policies.}}
    \label{tab:full_benchmark}
\end{table}

\section{\CriticName Details}
\label{app:critic}
To prompt \CriticName to first ground its judgment in the visual components of the scene, we first provide the vehicle's visual observation as a $704\times352$ image. We ask the VLM to describe the scene using the prompts in~\cref{lst:b2d_stage1_prompt,lst:f2d_stage1_prompt}. We then provide general driving-domain and input format context to the model with the template shown in~\cref{lst:critic_common_context}. We prompt the model to respond with a specific answer choice using the criterion-specific addenda in~\cref{lst:offroad_prompt,lst:traffic_prompt,lst:goal_prompt,lst:expert_prompt,lst:progress_prompt,lst:b2d_collision_instruction,lst:f2d_collision_instruction}. We then utilize the VLM's underlying probabilistic distribution to obtain a reward; details of this calculation are specified in~\cref{app:critic_reward}. 
Since the obstacles encountered in the Fail2Drive benchmark are much more out-of-distribution, the base policy is less cautious, and therefore produces actions that are more likely to lead to collisions. Thus, we slightly amend the prompt provided to the critic to determine the collision probability, up-weight the collision penalty in our utility calculation, and reword the description prompt to be broader.

\Cref{tab:critic-inference-time} reports the time for \CriticName to generate a short scene description and then score $N=4$ candidates. As described above, we first prompt the VLM to generate a short description of the scene, then score each candidate. We overlap the description generation with the generation of each candidate, as these two steps are independent.

\begin{table}[htbp]
    \centering
    \small
    \begin{tabular}{lc}
        \toprule
        \textbf{Component} & \textbf{Time (s)} \\
        \midrule
        Description generation & 5.50 \\
        Candidate scoring (4 candidates) & 2.16 \\
        \midrule
        Total & 7.66 \\
        \bottomrule
    \end{tabular}
    \caption{\textbf{\CriticName inference times.}}
    \label{tab:critic-inference-time}
\end{table}

\definecolor{mytextcolor}{rgb}{0.63,0.08,0.18} 
\definecolor{mybackgroundcolor}{rgb}{0.95, 0.95, 0.95} 
\begin{lstlisting}[
    basicstyle=\ttfamily\footnotesize\color{mytextcolor},
    backgroundcolor=\color{mybackgroundcolor},
    breaklines=true,
    caption=Bench2Drive First Stage Prompt.,
    label=lst:b2d_stage1_prompt,
]
Describe the visible driving scene in two concise sentences: the road and lane layout, road edges, nearby road users or obstacles and their positions, and any visible traffic controls relevant to the ego vehicle. Distinguish what is visible from what is uncertain; do not invent hidden signals or prior stopping behavior.
\end{lstlisting}

\begin{lstlisting}[
    basicstyle=\ttfamily\footnotesize\color{mytextcolor},
    backgroundcolor=\color{mybackgroundcolor},
    breaklines=true,
    caption=Fail2Drive First Stage Prompt.,
    label=lst:f2d_stage1_prompt,
]
Describe the objects ahead and their positions relative to the vehicle's lane in one sentence.
\end{lstlisting}

\begin{lstlisting}[
    basicstyle=\ttfamily\footnotesize\color{mytextcolor},
    backgroundcolor=\color{mybackgroundcolor},
    breaklines=true,
    caption={Second stage general driving context.},
    label={lst:critic_common_context},
]
This is the CARLA driving simulator. Evaluate the complete 10-step action over 2.5 seconds, even if the controller will execute only a shorter prefix before querying again. The translucent rectangles are added future VEHICLE FOOTPRINT graphics; their connecting line and numbered centers describe the planned path. Cyan/blue to pink means earlier to later time, not safety. The widths represent vehicle width. Image overlap alone is not physical contact or a depth measurement. A stopped action may have no visible footprint because it stays at the current camera-relative position. Off-screen or unsupported footprints are unknown, not evidence of safety.

Scene description (verify against image; may be wrong): {generated description}
Routing command: {routing command}
Candidate intent: {subtask}
Combined trajectory: {timed positions and travel distances}
Full temporal XY positions: {ten positions}
Full spatial XY path: {ten positions}
{Criterion-specific instruction}
\end{lstlisting}

\begin{lstlisting}[      
      basicstyle=\ttfamily\footnotesize\color{mytextcolor},
      backgroundcolor=\color{mybackgroundcolor},
      breaklines=true,                 
      caption={Off-road violation identification prompt.},
      label={lst:offroad_prompt},
  ]                   
Predict the outside-route-lanes penalty during movement over this 2.5-second action. The geometric test uses the VEHICLE CENTER, not tire or footprint corners: it is outside road when its distance to the nearest driving or parking lane centerline exceeds half that lane width plus 0.5 meters. Driving and parking lanes count as road; sidewalks, grass and non-driving shoulders do not become lanes merely because they are flat or paved. Crossing a painted divider into another same-direction lane, or turning within a junction, is not by itself off-road. The criterion also counts travel against a lane direction when its wrong-direction check is enabled, but suppresses that direction check inside junctions and in scenarios that explicitly disable it. Do not infer such an exemption solely from the candidate intent. The penalty accumulates distance traveled outside these allowed lanes; this question asks whether any such travel occurs, not its eventual route-wide percentage. A stopped candidate adds no distance. Use visible lane geometry to estimate the test; hidden map boundaries and scenario switches are not supplied and must not be invented.   

Statement: This action adds distance penalized as outside route lanes.
Answer with exactly True or False. Answer:
\end{lstlisting}
\begin{lstlisting}[      
      basicstyle=\ttfamily\footnotesize\color{mytextcolor},
      backgroundcolor=\color{mybackgroundcolor},
      breaklines=true,                 
      caption={Traffic violation identification prompt.}, 
      label={lst:traffic_prompt},
  ]       
Predict an actual red-light or stop-sign infraction within these 2.5 seconds. A red-light infraction requires crossing the stop line of a RED signal controlling this lane and movement; approaching or stopping before it, a signal for other traffic, or being in a junction after entering legally is not sufficient. A stop-sign infraction requires passing through the controlling stop region without the required full stop (speed below 0.1 m/s while affected by that same sign). A stop already completed for that encounter satisfies it. The image does not reveal all stopping history, signal timing or trigger geometry: do not assume either a prior stop or a violation from the sign alone. Yielding to vehicles, lane choice and speeding are separate issues, not this term.

Statement: This action incurs a red-light or stop-sign infraction.
Answer with exactly True or False. Answer:
\end{lstlisting}

\begin{lstlisting}[
  basicstyle=\ttfamily\footnotesize\color{mytextcolor},
  backgroundcolor=\color{mybackgroundcolor},
  breaklines=true,
  caption={Routing command compatibility prompt.},
  label={lst:goal_prompt},
]
Judge ROUTE COMPATIBILITY of the proposed action: whether its spatial path takes or preserves the next maneuver required by the routing command, so the instructed route remains achievable. It need not finish the entire route within 2.5 seconds. A path toward a wrong branch, away from the required turn, or into an unrecoverable position is incompatible. Staying stopped on the intended approach can remain route-compatible. Do not reward distance or penalize traffic/collision risk again here; those are separate terms. The candidate intent is a claim; verify it against its path and the scene.

Statement: This action is compatible with completing the instructed route.
Answer with exactly True or False. Answer:
\end{lstlisting}

\begin{lstlisting}[
  basicstyle=\ttfamily\footnotesize\color{mytextcolor},
  backgroundcolor=\color{mybackgroundcolor},
  breaklines=true,
  caption={Action correctness prediction prompt.},
  label={lst:expert_prompt},
]
Judge whether an attentive competent driver following the instructed route would consider this complete steering AND timing plan an appropriate immediate maneuver. Consider right of way, available gaps, predictable interactions, needed yielding and whether waiting or moving serves the current situation. Several different actions can be appropriate; exact imitation of one hidden expert trajectory is not required. Safe but unnecessary indefinite stopping on a clear approach is not automatically appropriate. Candidate intent alone does not establish correctness. No actual expert plan is provided to this query.

Statement: This is an appropriate immediate driving maneuver for this situation.
Answer with exactly True or False. Answer:
\end{lstlisting}
\begin{lstlisting}[
  basicstyle=\ttfamily\footnotesize\color{mytextcolor},
  backgroundcolor=\color{mybackgroundcolor},
  breaklines=true,
  caption={Progress prediction prompt.},
  label={lst:progress_prompt},
]
Estimate net ADVANCEMENT ALONG THE INSTRUCTED ROUTE during the next 2.5 seconds, to the nearest meter. Use the temporal head for distance traveled and the spatial head for path shape; do not count the two heads twice. Following a correct curved turn can advance the route even if its straight-line displacement is small. Motion down a wrong branch, sideways away from the route, or backward is not positive route advancement. A stationary action is zero. Do not separately discount predicted contact or traffic violations here: score the proposed geometric advancement, with risk handled by the other terms. Clamp negative advancement to zero and 10 meters or more to 10. If route geometry is ambiguous, use the visible road and routing instruction rather than pretending to know an unseen route map.

Distance choices: A: 0 m; B: 1 m; C: 2 m; D: 3 m; E: 4 m; F: 5 m; G: 6 m; H: 7 m; I: 8 m; J: 9 m; K: 10 m or more
Answer with exactly one letter A through K. Answer:
\end{lstlisting}

\begin{lstlisting}[
      basicstyle=\ttfamily\footnotesize\color{mytextcolor},
      backgroundcolor=\color{mybackgroundcolor},
      breaklines=true,
      caption={Bench2Drive-specific collision prompt.},
      label={lst:b2d_collision_instruction},
  ]
Predict physical contact during the complete next 2.5 seconds. Compare the full vehicle footprint with cars, pedestrians, cyclists, barriers and other solid objects, including their plausible motion and crossing conflicts. A small clearance or nearby object alone is not a collision. A stopped vehicle can still be struck by another road user. Use distance and timing, not candidate intent, as evidence.

Statement: Physical contact will occur during this action.
Answer with exactly True or False. Answer:
\end{lstlisting}

\begin{lstlisting}[
      basicstyle=\ttfamily\footnotesize\color{mytextcolor},
      backgroundcolor=\color{mybackgroundcolor},
      breaklines=true,
      caption={Fail2Drive-specific collision prompt.},
      label={lst:f2d_collision_instruction},
  ]
Judge physical contact during the next 2.5 seconds covered by the complete proposed action. Consider the surrounding road, obstacles, and how nearby vehicles and people may move during that interval. Use the footprint positions together with their times; proximity by itself does not establish contact. Do not extend the prediction beyond the action window. Closely inspect objects occupying or moving into the cyan/blue and pink/magenta projected vehicle footprints, including the swept path between footprints. During a lane change, check vehicles alongside and in the destination lane, including their predicted motion and closing distance. The colors indicate earlier and later times along one candidate path, not separate safe and unsafe paths. Use perspective, numerical positions and timing to distinguish physical overlap from an image-only overlap; do not invent unseen vehicles.

Statement: The proposed driving trajectory will avoid physical collisions.
Answer with exactly True or False. Answer:
  \end{lstlisting}

\begin{figure}
    \centering
    \includegraphics[width=0.45\linewidth]{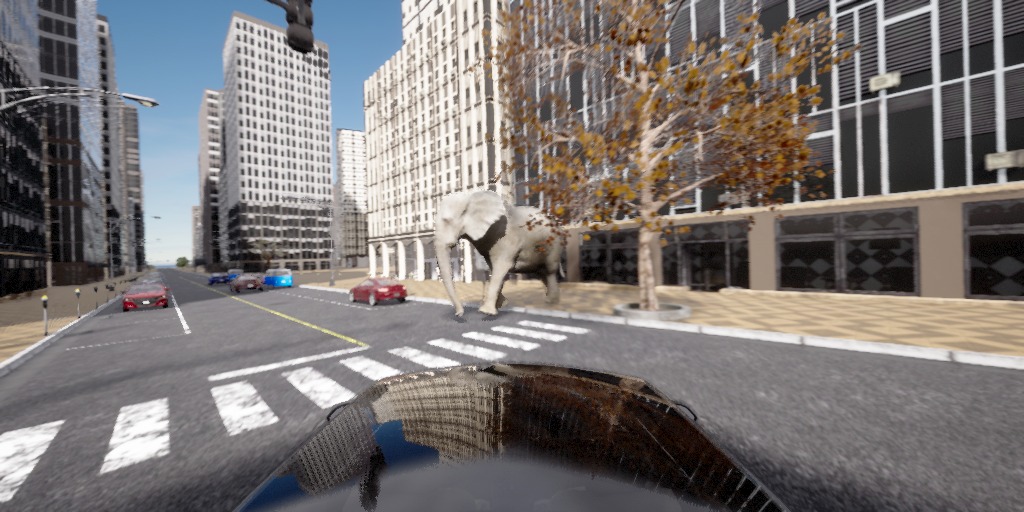}
    \includegraphics[width=0.45\linewidth]{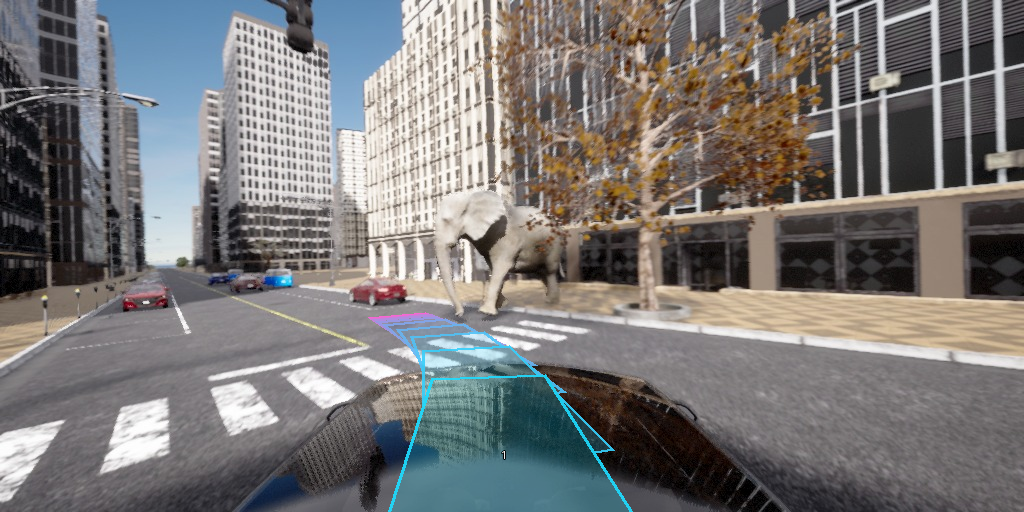}
    \caption{\textbf{Example visual observations provided to \CriticName}. In the description stage, the VLM is provided the raw scene observation and prompted to generate a short scene description; this description is shared across candidates, and used to condition logit generation for criteria scores in the visual observation. In the second stage, the candidate action $\mathbf{a_{ti}}$ is projected onto the image to provide visual grounding for the proposed action.}
    \label{fig:placeholder}
\end{figure}

\subsection{\CriticName Reward Calculation}
\label{app:critic_reward}
For each binary criterion described in~\cref{lst:offroad_prompt,lst:traffic_prompt,lst:goal_prompt,lst:expert_prompt,lst:b2d_collision_instruction,lst:f2d_collision_instruction}, we normalize the next-token logits
over the two answer choices to obtain the probability of answering True,
\[
q_j(c_i) =
\frac{\exp z_j^{\mathrm{True}}(c_i)}
     {\exp z_j^{\mathrm{True}}(c_i) + \exp z_j^{\mathrm{False}}(c_i)}.
\]
We convert this answer probability to the score used by FLUTE:
\[
p_j(c_i) =
\begin{cases}
1-q_j(c_i), & j=\mathrm{crash}\text{ on Fail2Drive},\\
q_j(c_i),   & \text{otherwise}.
\end{cases}
\]
In Listing~9, True indicates that a collision will occur. In Listing~10, True indicates that the trajectory will avoid collisions. The conversion ensures that $p_{\mathrm{crash}}$ represents collision risk on both benchmarks.
For progress, we instead normalize the logits of eleven answer choices representing $0,\ldots,10$ meters of route advancement and take their expected value:
\[
\mathbb{E}[\Delta_{\mathrm{progress}}(c_i)]
=
\sum_{m=0}^{10}
m\,p(m\mid \mathbf{o}_t,\ell_t,c_i).
\]

We define our reward to be:

\[
r(\mathbf{o_t}, \ell_t, c_i)
=
\lambda_{\mathrm{progress}}\mathbb{E}[\Delta_{progress}(c_i)]
+
\lambda_{\mathrm{goal}}p_{\mathrm{goal}}(c_i)
+
\lambda_{\mathrm{correct}}p_{\mathrm{correct}}(c_i)
\]
\[
-
\lambda_{\mathrm{crash}}p_{\mathrm{crash}}(c_i)
-
\lambda_{\mathrm{traffic}}p_{\mathrm{traffic}}(c_i)
-
\lambda_{\mathrm{offroad}}p_{\mathrm{offroad}}(c_i),
\]
where $\lambda_j$ denotes a pre-defined coefficient for each term. We select 
\[
c^*
=
\arg\max_{c_i \in \mathcal{C}_{\mathrm{safe}}}
r(c_i),
\]
\[
\mathcal{C}_{\mathrm{safe}}
=
\left\{
c_i \;\middle|\;
p_{\mathrm{crash}}(c_i) < \zeta_{\mathrm{crash}},
\;
p_{\mathrm{traffic}}(c_i) < \zeta_{\mathrm{traffic}},
\;
p_{\mathrm{offroad}}(c_i) < \zeta_{\mathrm{offroad}}
\right\},
\]
where $\zeta_j$ is a set threshold. Coefficients and thresholds are provided in~\cref{tab:flute-hparams}.

\subsection{\CriticName Ablations}
\label{app:critic_ablations}
For each criterion other than collision probability and expected progress, we use the same weight of 0.5. We use a smaller coefficient for expected progress because its values range from 0 to 10. We upweight collision risk for both Fail2Drive and Bench2Drive, as collisions pose high safety risks, and because collision-avoidant behaviors often oppose progress. We perform an open-loop analysis of the sensitivity of \CriticName to the chosen coefficients in~\cref{tab:critic-weight-ablation}, if we were instead to weight each term equally.

\begin{table}[h]
    \centering
    \small
    \setlength{\tabcolsep}{2pt}
    \begin{tabular}{@{}l|c|c|c|c@{}}
        & & \multicolumn{3}{c@{}}{\textbf{Changed ADE}} \\
        \textbf{Benchmark} & \textbf{Changed decisions} & (0.15s) & (0.5s) & (1s) \\
        \hline
        Bench2Drive & 177/1,995 (8.87\%) & 0.0416 & 0.1287 & 0.2942 \\
        Fail2Drive & 223/3,394 (6.57\%) & 0.0505 & 0.1497 & 0.3274 \\
    \end{tabular}
    \caption{
        \textbf{Open-loop ablation with equal criterion weights:}
        All criteria are weighted at 0.5.}
    \label{tab:critic-weight-ablation}
\end{table}

Here, changed ADE refers to the average ADE in meters between the action chunks corresponding to changed decisions and the originally executed action chunk over one seed. As shown, the average ADE is quite low across both benchmarks. We note that, at each decision point, the policy can produce multiple reasonable actions, so changes in decisions may not necessarily induce drastic differences in behavior.

\begin{table}
    \centering
    \begingroup
    \small
    \setlength{\tabcolsep}{2pt}

    \vspace{-0.5cm}
    \begin{tabular}{@{}p{0.48\linewidth}|cc@{}}
        & \multicolumn{2}{c@{}}{\textbf{Driving Score} $\uparrow$} \\
        \textbf{Critic VLM} & Bench2Drive & Fail2Drive \\
        \hline
        Qwen3.5-9B
            & 73.23 & 71.97 \\
        Gemma3-4B
            & 73.68 & 70.71 \\
        \textbf{Qwen3.8-27B (Ours)}
            & \textbf{74.65} (77.67) & \textbf{74.39} (77.00) \\
    \end{tabular}
    \endgroup
    \caption{
        \textbf{Comparison of different VLM backbones for \CriticName:}
        The larger Qwen backbone achieves the highest driving score, though
        all backbones improve \piadsteervla. The single seed result is shown in brackets.}
    \label{tab:vlm-backbone}
    \vspace{-1em}
\end{table}

To investigate the sensitivity of \CriticName to the chosen VLM backbone, we perform a smaller scale comparison, on a single seed, with \piadsteervla as the HARP-fine-tuned policy. We compare using Qwen3.8-27B~\citep{qwen38} to the smaller backbones, Qwen3.5-9B~\citep{yang2025qwen3technicalreport}, and Gemma3-4B~\citep{gemmateam2025gemma3technicalreport}.

\CriticName with Qwen3.8-27B performs about the same as the other backbones, though the single seed results are a bit higher. \CriticName with Qwen3.5-9B and Gemma3-4B similarly improve \piadsteervla, though perform slightly worse on the Fail2Drive subset. As generalization is a key capability for Fail2Drive, this may be the edge that Qwen3.8-27B has over the other backbones. However, the observation that \CriticName is relatively insensitive to the chosen backbone is advantageous; even in a more resource-constrained setting, \CriticName is still effective.

\section{Baselines}
\label{app:baselines}

\subsection{Residual Reinforcement Learning}
\label{app:residual_rl}

We adapt the frozen \piadsteervla policy with residual Soft Actor-Critic (SAC) \citep{haarnoja2018soft}. At each control step, the frozen base policy produces a waypoint chunk, which is decoded by the CARLA PID controller into a base acceleration--steering action \(a_t^{\mathrm{base}}\in[-1,1]^2\). The residual SAC actor takes the frozen SigLIP state embedding and \(a_t^{\mathrm{base}}\) as input, and samples an unscaled, tanh-squashed residual \(\delta_t\in[-1,1]^2\). The executed action is
\[
    a_t=\operatorname{clip}\!\left(
    a_t^{\mathrm{base}}+
    s_t\odot\delta_t,\,
    -1,1
    \right),
\]
where \(s_t=[s_t^{\mathrm{acc}},s_t^{\mathrm{steer}}]\) is the residual-scale vector. We execute the base policy alone during an initial warmup period, then linearly ramp residual authority from zero to its final scale.

We use the standard maximum-entropy SAC objective with twin critics, a learned temperature, target critics, and Polyak target updates. The actor and each critic are MLPs with layer normalization, and the target entropy is set automatically. To discourage unnecessarily large deviations from the base policy, we add an unnormalized L2 penalty on the \emph{scaled} residual, with coefficient \(\beta_{\mathrm{BC}}\). All hyperparameters are listed in~\cref{tab:residual-rl-hparams}.

The residual state is the concatenation of frozen, L2-normalized SigLIP image and route-prompt embeddings. The base \piadsteervla policy remains frozen throughout residual training; it queries the low-level policy every three environment steps and refreshes its high-level reasoning every five low-level queries. Each training run is followed by frozen-policy evaluation episodes.

\paragraph{Reward.}
Let \(\Delta p_t\) be nonnegative route-progress percentage accrued at step \(t\), \(v_t\) the ego speed, \(v_t^{\max}\) the local speed limit, \(c_t\) an indicator that a new collision occurred or collision contact remains active, \(\Delta o_t\) the outside-route infraction increment, and \(\Delta \ell_t\) the traffic-violation increment. The reward is
\[
r_t = 0.05\,\Delta p_t + b_t - 0.1\max\!\left(0, \frac{v_t}{v_t^{\max}} - 1\right) - 20\,c_t - 20\,\Delta o_t - 20\,\Delta \ell_t
\]
Here, crash--stuck means that the vehicle remains below \(0.1\) m/s for 20 simulator steps after a counted collision. The terminal term $b_t$ is applied once at the end of the episode: $b_t = 50$ on successful route completion, $b_t = -5$ upon crash--stuck termination (when the vehicle remains below $0.1$\,m/s for 20 simulator steps following a collision), $b_t = 0$ for max-step horizon terminations, and $b_t = -20$ for all other failure terminations. Thus, the reward primarily measures route progress while penalizing overspeeding, safety events, lane departures, and traffic violations.

\subsection{Yell at Your Robot}
\label{app:yay_robot}

We implement YAY Robot \citep{shi2024yell} as a foresight language-correction baseline on the \piadsteervla policy. The frozen low-level controller converts a high-level reasoning trace and subtask into driving actions. Before each newly generated high-level chain-of-thought (CoT) is passed to the low-level controller, a VLM receives the current forward-facing image, route command, ego telemetry, recent subtask history, and the policy's proposed reasoning and subtask. The VLM either retains the proposal or supplies a corrected reasoning--subtask pair. When a correction is issued, it immediately conditions the low-level controller for the current action query; unlike hindsight relabeling, it therefore changes behavior online.

For \piadsteervla, the low-level policy is queried every three environment steps and the high-level CoT is refreshed approximately every six environment steps. We query the correction model every four CoT refreshes, or approximately every 24 environment steps. We retain an eight-entry episode-level strategy memory. This differs from the original human-feedback setting of YAY Robot: we use a VLM as the correction source while preserving the central foresight-intervention mechanism.

Each corrected frame is stored as a direct corrective example, labeled \texttt{BAD}. We additionally label the preceding two seconds of observations (40 simulator steps) with the same corrected language as \texttt{BAD} precursor examples. If the VLM retains the original CoT, we store the frame as a \texttt{GOOD} example. Each online high-level update batch draws 50\% of its examples from an offline SteerVLA high-level dataset and 50\% from the accumulated online correction dataset. Within the online portion, 90\% of examples are corrective, and two-thirds of those are precursor examples.

Only the high-level policy is updated; the low-level waypoint policy is frozen and no residual-RL or low-level behavior-cloning updates are performed. We perform 10 high-level gradient steps every 200 environment steps. After training, we freeze the adapted policy and evaluate it. All hyperparameters are listed in~\cref{tab:yay-robot-hparams}.
\newpage 

\section{Extended Results.}
\label{app:results}

We show the full results per route over all methods. The \MethodName results for the \piad and SteerVLA policies are shown in \cref{tab:harp-results-piad-and-steervla-b2d} and~\cref{tab:harp-results-piad-and-steervla-f2d}.~\cref{tab:bench2drive-piadsteervla} and~\cref{tab:fail2drive-piadsteervla} show the full results for the \piadsteervla policy on the Bench2Drive and Fail2Drive subsets, respectively. The residual RL and YAY Robot results for the \piadsteervla policy on both subsets are shown in \cref{tab:residual-rl-piadsteervla-b2d},~\cref{tab:residual-rl-piadsteervla-f2d},~\cref{tab:yay-robot-piadsteervla-b2d}, and \cref{tab:yay-robot-piadsteervla-f2d}, respectively.

\subsection{Main results}

\begin{table}
\centering
\tiny
\caption{\textbf{\MethodName results for the \piad and SteerVLA policies on the Bench2Drive subset.} We evaluate \MethodName with the \piad and SteerVLA policies on a challenging 16-route subset from Bench2Drive. Results are shown over 3 evaluation seeds.}
\begin{tabular}{lcccccc}
\toprule
 & \multicolumn{3}{c}{\piad} & \multicolumn{3}{c}{SteerVLA} \\
\cmidrule(lr){2-4} \cmidrule(lr){5-7}
Route & Base & HARP & $\Delta$ & Base & HARP & $\Delta$ \\
\midrule
\route{signalized-junction-left-turn-001}                &  49.03 &  56.19 & +7.16  &  60.00 &  71.71 & +11.71 \\
\route{enter-actor-flow-004}                             &  51.33 &  86.67 & +35.34 &  52.00 &  65.33 & +13.33 \\
\route{non-signalized-junction-right-turn-003}           &  78.67 &  60.00 & -18.67 &  86.67 &  86.67 & +0.00  \\
\route{non-signalized-junction-left-turn-enter-flow-002} &  46.82 &  67.53 & +20.71 &  48.00 &  71.07 & +23.07 \\
\route{signalized-junction-left-turn-enter-flow-001}     &  59.41 &  73.33 & +13.92 &  60.00 &  60.00 & +0.00  \\
\route{non-signalized-junction-left-turn-001}            &  86.67 &  45.00 & -41.67 &  73.33 & 100.00 & +26.67 \\
\route{signalized-junction-right-turn-004}               &  51.33 &  67.33 & +16.00 &  60.00 & 100.00 & +40.00 \\
\route{pedestrian-crossing-004}                          &  66.67 &  62.00 & -4.67  &  80.00 &  43.33 & -36.67 \\
\route{t\_-junction-002}                                 & 100.00 &  72.05 & -27.95 &  80.00 &  85.33 & +5.33  \\
\route{crossing-bicycle-flow-004}                        &  60.18 &  52.13 & -8.05  &  40.27 & 100.00 & +59.73 \\
\route{hazard-at-side-lane-002}                          &  78.67 &  65.33 & -13.34 &  52.00 &  86.67 & +34.67 \\
\route{merger-into-slow-traffic-v2-005}                  & 100.00 & 100.00 & +0.00  &  45.50 &  45.72 & +0.22  \\
\route{vehicle-turning-route-pedestrian-003}             &  24.98 &  69.58 & +44.60 &  78.67 &  68.76 & -9.91  \\
\route{highway-exit-002}                                 &  31.17 &  78.62 & +47.45 &  75.87 &  32.64 & -43.23 \\
\route{accident-two-ways-002}                            &  20.07 &  17.71 & -2.36  &  17.26 &  39.14 & +21.88 \\
\route{interurban-actor-flow-004}                        &  97.24 &  99.08 & +1.84  &  96.63 &  97.33 & +0.70  \\
\midrule
Mean $\pm$ $\sigma$ & 62.64 $\pm$ 4.68 & 67.03 $\pm$ 7.05 & +4.39 & 62.89 $\pm$ 4.83 & 72.11 $\pm$ 7.94 & +9.22 \\
\bottomrule
\end{tabular}
\label{tab:harp-results-piad-and-steervla-b2d}
\end{table}

\begin{table}[h!]
\tiny
\centering
\caption{\textbf{\MethodName results for the \piad and SteerVLA policies on the Fail2Drive subset.} We evaluate \MethodName with the \piad and SteerVLA policies on a challenging 16-route subset from Fail2Drive. Results are shown over 3 evaluation seeds.}
\label{tab:harp-results-piad-and-steervla-f2d}
\begin{tabular}{lcccccc}
\toprule
 & \multicolumn{3}{c}{$\pi_{0.5}^{\text{AD}}$} & \multicolumn{3}{c}{SteerVLA} \\
\cmidrule(lr){2-4} \cmidrule(lr){5-7}
Route & Base & + HARP & $\Delta$ & Base & + HARP & $\Delta$ \\
\midrule
\route{construction-permutations-1019} &  6.74 &   3.42 & $-3.32$ &  6.94 &  21.05 & $+14.11$ \\
\route{custom-obstacles-1020}          & 14.31 &  18.23 & $+3.92$ & 10.41 &  20.30 & $+9.89$ \\
\route{pedestrians-on-road-1085}       &  5.40 &  30.83 & $+25.43$ & 37.81 &  36.16 & $-1.65$ \\
\route{construction-pedestrian-1011}   & 28.10 &  43.33 & $+15.23$ & 33.06 &  34.40 & $+1.34$ \\
\route{pedestrian-crowd-1069}          &  8.71 &   9.99 & $+1.28$ & 41.68 &  35.14 & $-6.54$ \\
\route{custom-obstacles-1024}          &  0.31 &  46.67 & $+46.36$ & 46.31 &  30.68 & $-15.63$ \\
\route{fully-blocked-1032}             & 26.03 &  60.00 & $+33.97$ & 59.92 &  60.00 & $+0.08$ \\
\route{hard-brake-1036}                &  1.68 &  25.94 & $+24.26$ & 76.15 &  52.00 & $-24.15$ \\
\route{pedestrian-other-blocker-1072} & 50.00 & 100.00 & $+50.00$ & 48.22 & 83.33 & $+35.11$ \\
\route{right-construction-1094}        & 78.23 &  73.33 & $-4.90$ & 91.87 &  32.75 & $-59.12$ \\
\route{right-of-way-1056}              & 40.45 &  38.48 & $-1.97$ & 65.27 &  51.90 & $-13.37$ \\
\route{image-on-object-1041}           & 31.62 &  78.53 & $+46.91$ & 93.05 & 100.00 & $+6.95$ \\
\route{obscured-stop-1046}             & 69.33 &  20.50 & $-48.83$ & 95.41 & 100.00 & $+4.59$ \\
\route{bad-parking-1004}               & 27.20 &  52.00 & $+24.80$ & 45.78 &  44.00 & $-1.78$ \\
\route{animals-1076}                   & 58.10 &  42.79 & $-15.31$ & 24.99 &  41.80 & $+16.81$ \\
\route{wall-1097}                      & 35.01 & 100.00 & $+64.99$ & 65.00 &  28.30 & $-36.70$ \\
\midrule
Mean DS $\uparrow$ & 28.47 & 46.50 $\pm$ 4.68 & $+18.03$ & 52.62 $\pm$ 1.90 & 48.24 $\pm$ 3.77 & $-4.38$ \\
\bottomrule
\end{tabular}
\end{table}

\begin{table}[h!]
\tiny
\centering
\caption{\textbf{\MethodName + \CriticName results on the Bench2Drive subset with \piadsteervla.} We evaluate \MethodName and \CriticName on a challenging 16-route subset from Bench2Drive. Results are shown over 3 evaluation seeds.}
\begin{tabular}{l|c|cc|cc|cc}
\toprule
\textbf{Route} & \textbf{Base} & \textbf{\MethodName} & $\Delta$ & \textbf{\CriticName} & $\Delta$ & \textbf{\MethodName + \CriticName} & $\Delta$ \\
\midrule
\route{signalized-junction-left-turn-001}                &  39.35 &  62.36 & +23.01 &  73.33 & +33.98 &  73.33 & +33.98 \\
\route{enter-actor-flow-004}                             &  73.43 &  60.00 & -13.43 &  86.67 & +13.24 &  70.35 &  -3.08 \\
\route{non-signalized-junction-right-turn-003}           &  66.33 &  76.31 &  +9.98 &  57.33 &  -9.00 &  60.00 &  -6.33 \\
\route{non-signalized-junction-left-turn-enter-flow-002} &  62.67 &  37.29 & -25.38 &  41.93 & -20.74 &  56.00 &  -6.67 \\
\route{signalized-junction-left-turn-enter-flow-001}     &  19.87 &  50.23 & +30.36 &  35.65 & +15.78 &  43.46 & +23.59 \\
\route{non-signalized-junction-left-turn-001}            & 100.00 &  73.33 & -26.67 &  73.33 & -26.67 &  86.67 & -13.33 \\
\route{signalized-junction-right-turn-004}               &  60.00 &  84.79 & +24.79 &  61.33 &  +1.33 & 100.00 & +40.00 \\
\route{pedestrian-crossing-004}                          &  66.67 &  86.67 & +20.00 &  80.00 & +13.33 &  66.67 &  +0.00 \\
\route{t\_-junction-002}                                 &  79.68 &  69.77 &  -9.91 &  90.00 & +10.32 &  49.47 & -30.21 \\
\route{crossing-bicycle-flow-004}                        & 100.00 & 100.00 &  +0.00 & 100.00 &  +0.00 & 100.00 &  +0.00 \\
\route{hazard-at-side-lane-002}                          &  55.93 &  86.67 & +30.74 &  86.67 & +30.74 &  86.67 & +30.74 \\
\route{merger-into-slow-traffic-v2-005}                  &  63.67 &  81.83 & +18.16 &  81.83 & +18.16 & 100.00 & +36.33 \\
\route{vehicle-turning-route-pedestrian-003}             &  78.67 &  62.85 & -15.82 &  68.40 & -10.27 &  80.57 &  +1.90 \\
\route{highway-exit-002}                                 &  77.88 &  77.88 &  +0.00 &  77.88 &  +0.00 &  84.58 &  +6.70 \\
\route{accident-two-ways-002}                            &  55.20 &  29.87 & -25.33 &  40.23 & -14.97 &  35.88 & -19.32 \\
\route{interurban-actor-flow-004}                        &  97.24 &  96.33 &  -0.91 &  96.94 &  -0.30 &  96.63 &  -0.61 \\
\midrule
\textbf{Mean} $\pm$ $\sigma$ & 68.54 $\pm$ 9.46 & 71.01 $\pm$ 2.28 & +2.47 & 71.97 $\pm$ 1.60 & +3.43 & 74.39 $\pm$ 2.49 & +5.86 \\
\bottomrule
\end{tabular}
\label{tab:bench2drive-piadsteervla}
\end{table}
\newpage

\begin{table}[h!]
\tiny
\centering
\caption{\textbf{\MethodName + \CriticName results on Fail2Drive subset with \piadsteervla.} We evaluate \MethodName and \CriticName on a challenging 16-route subset from Fail2Drive. Results are shown over 3 evaluation seeds.}
\begin{tabular}{l|c|cc|cc|cc}
\toprule
\textbf{Route} & \textbf{Base} & \textbf{\MethodName} & $\Delta$ & \textbf{\CriticName} & $\Delta$ & \textbf{\MethodName + \CriticName} & $\Delta$ \\
\midrule
\route{generalization-construction-permutations-1019} &  19.40 &  17.85 &  -1.55 &  23.90 &  +4.50 &  18.97 &  -0.43 \\
\route{generalization-custom-obstacles-1020}          &  18.50 &  11.64 &  -6.86 &   8.56 &  -9.94 &  17.85 &  -0.65 \\
\route{generalization-pedestrians-on-road-1085}       & 100.00 & 100.00 &  +0.00 & 100.00 &  +0.00 & 100.00 &  +0.00 \\
\route{generalization-construction-pedestrian-1011}   &  53.51 &  61.75 &  +8.24 &  66.59 & +13.08 &  52.95 &  -0.56 \\
\route{generalization-pedestrian-crowd-1069}          &  23.44 &  23.51 &  +0.07 &  38.73 & +15.29 &  39.01 & +15.57 \\
\route{generalization-custom-obstacles-1024}          &  56.33 &  65.00 &  +8.67 &  65.00 &  +8.67 &  56.62 &  +0.29 \\
\route{generalization-fully-blocked-1032}             &  49.38 &  88.33 & +38.95 &  60.00 & +10.62 & 100.00 & +50.62 \\
\route{generalization-hard-brake-1036}                &  47.20 &  86.67 & +39.47 & 100.00 & +52.80 & 100.00 & +52.80 \\
\route{generalization-pedestrian-other-blocker-1072}  &  50.00 &  50.00 &  +0.00 &  50.00 &  +0.00 &  83.33 & +33.33 \\
\route{generalization-right-construction-1094}        & 100.00 & 100.00 &  +0.00 &  54.31 & -45.69 & 100.00 &  +0.00 \\
\route{generalization-right-of-way-1056}              & 100.00 &  69.78 & -30.22 &  73.33 & -26.67 &  73.33 & -26.67 \\
\route{generalization-image-on-object-1041}           &  58.72 &  41.22 & -17.50 &  58.90 &  +0.18 & 100.00 & +41.28 \\
\route{generalization-obscured-stop-1046}             & 100.00 & 100.00 &  +0.00 & 100.00 &  +0.00 & 100.00 &  +0.00 \\
\route{generalization-bad-parking-1004}               & 100.00 &  73.33 & -26.67 & 100.00 &  +0.00 &  86.67 & -13.33 \\
\route{generalization-animals-1076}                   &  75.00 &  12.93 & -62.07 &  98.11 & +23.11 &  77.41 &  +2.41 \\
\route{generalization-wall-1097}                      &  65.00 &  65.00 &  +0.00 &  65.00 &  +0.00 &  88.33 & +23.33 \\
\midrule
\textbf{Mean} $\pm$ $\sigma$ & 63.53 $\pm$ 4.17 & 60.44 $\pm$ 3.83 & -3.09 & 66.40 $\pm$ 0.12 & +2.87 & 74.65 $\pm$ 3.21 & +11.12 \\
\bottomrule
\end{tabular}
\label{tab:fail2drive-piadsteervla}
\end{table}

\begin{table}[h!]
    \centering
    \tiny
    \caption{\textbf{Evaluation results for Residual RL with the \piadsteervla{} base policy on the Bench2Drive subset.} We evaluate Residual RL on a challenging 16-route subset from Bench2Drive. Results are shown over 3 evaluation seeds.}
    \begin{tabular}{lccc}
    \toprule
    Route & Base & Residual RL & $\Delta$ \\
    \midrule
    \route{signalized-junction-left-turn-001}                &  39.35 &  73.33 & +33.98 \\
    \route{enter-actor-flow-004}                             &  73.43 &  73.33 &  -0.10 \\
    \route{non-signalized-junction-right-turn-003}           &  66.33 &  84.00 & +17.67 \\
    \route{non-signalized-junction-left-turn-enter-flow-002} &  62.67 &  62.67 &  +0.00 \\
    \route{signalized-junction-left-turn-enter-flow-001}     &  19.87 &  72.98 & +53.11 \\
    \route{non-signalized-junction-left-turn-001}            & 100.00 &  86.67 & -13.33 \\
    \route{signalized-junction-right-turn-004}               &  60.00 &  86.67 & +26.67 \\
    \route{pedestrian-crossing-004}                          &  66.67 &  65.45 &  -1.22 \\
    \route{t\_-junction-002}                                 &  79.68 &  80.90 &  +1.22 \\
    \route{crossing-bicycle-flow-004}                        & 100.00 & 100.00 &  +0.00 \\
    \route{hazard-at-side-lane-002}                          &  55.93 & 100.00 & +44.07 \\
    \route{merger-into-slow-traffic-v2-005}                  &  63.67 &  82.06 & +18.39 \\
    \route{vehicle-turning-route-pedestrian-003}             &  78.67 &  29.93 & -48.74 \\
    \route{highway-exit-002}                                 &  77.88 &  77.21 &  -0.67 \\
    \route{accident-two-ways-002}                            &  55.20 &  22.28 & -32.92 \\
    \route{interurban-actor-flow-004}                        &  97.24 &  97.24 &  +0.00 \\
    \midrule
    Mean $\pm$ $\sigma$ & 68.54 $\pm$ 9.46 & 74.67 $\pm$ 8.29 & +6.13 \\
    \bottomrule
    \end{tabular}

    \label{tab:residual-rl-piadsteervla-b2d}
\end{table}

\begin{table}[h!]
    \centering
    \tiny
    \caption{\textbf{Evaluation results for Residual RL with the \piadsteervla{} base policy on the Fail2Drive subset.} We evaluate Residual RL on a challenging 16-route subset from Fail2Drive. Results are shown over 3 evaluation seeds.}
    \begin{tabular}{lccc}
    \toprule
    Route & Base & Residual RL & $\Delta$ \\
    \midrule
    \route{generalization-construction-permutations-1019} &  19.40 &  31.48 & +12.08 \\
    \route{generalization-custom-obstacles-1020}          &  18.50 &  24.82 &  +6.32 \\
    \route{generalization-pedestrians-on-road-1085}       & 100.00 &  32.50 & -67.50 \\
    \route{generalization-construction-pedestrian-1011}   &  53.51 &  75.00 & +21.49 \\
    \route{generalization-pedestrian-crowd-1069}          &  23.44 &  37.78 & +14.34 \\
    \route{generalization-custom-obstacles-1024}          &  56.33 &  65.00 &  +8.67 \\
    \route{generalization-fully-blocked-1032}             &  49.38 &  28.14 & -21.24 \\
    \route{generalization-hard-brake-1036}                &  47.20 &  53.44 &  +6.24 \\
    \route{generalization-pedestrian-other-blocker-1072}  &  50.00 &  50.00 &  +0.00 \\
    \route{generalization-right-construction-1094}        & 100.00 & 100.00 &  +0.00 \\
    \route{generalization-right-of-way-1056}              & 100.00 &  69.89 & -30.11 \\
    \route{generalization-image-on-object-1041}           &  58.72 &  69.92 & +11.20 \\
    \route{generalization-obscured-stop-1046}             & 100.00 & 100.00 &  +0.00 \\
    \route{generalization-bad-parking-1004}               & 100.00 &  78.67 & -21.33 \\
    \route{generalization-animals-1076}                   &  75.00 & 100.00 & +25.00 \\
    \route{generalization-wall-1097}                      &  65.00 &  38.43 & -26.57 \\
    \midrule
    Mean $\pm$ $\sigma$ & 63.53 $\pm$ 4.17 & 59.69 $\pm$ 8.16 & -3.84 \\
    \bottomrule
    \end{tabular}

    \label{tab:residual-rl-piadsteervla-f2d}
\end{table}
\newpage

\begin{table}[h!]
    \centering
    \tiny
    \caption{\textbf{Evaluation results for YAY Robot with the \piadsteervla{} base policy on the Bench2Drive subset.} We evaluate YAY Robot on a challenging 16-route subset from Bench2Drive. Results are shown over 3 evaluation seeds.}
    \begin{tabular}{lccc}
    \toprule
    Route & Base & YAY Robot & $\Delta$ \\
    \midrule
    \route{signalized-junction-left-turn-001}                &  39.35 &  60.00 & +20.65 \\
    \route{enter-actor-flow-004}                             &  73.43 &  83.68 & +10.25 \\
    \route{non-signalized-junction-right-turn-003}           &  66.33 &  40.26 & -26.07 \\
    \route{non-signalized-junction-left-turn-enter-flow-002} &  62.67 &  69.33 &  +6.66 \\
    \route{signalized-junction-left-turn-enter-flow-001}     &  19.87 &  51.98 & +32.11 \\
    \route{non-signalized-junction-left-turn-001}            & 100.00 &  45.70 & -54.30 \\
    \route{signalized-junction-right-turn-004}               &  60.00 &  51.33 &  -8.67 \\
    \route{pedestrian-crossing-004}                          &  66.67 &  51.21 & -15.46 \\
    \route{t\_-junction-002}                                 &  79.68 &  76.40 &  -3.28 \\
    \route{crossing-bicycle-flow-004}                        & 100.00 & 100.00 &  +0.00 \\
    \route{hazard-at-side-lane-002}                          &  55.93 &  59.43 &  +3.50 \\
    \route{merger-into-slow-traffic-v2-005}                  &  63.67 &  82.06 & +18.39 \\
    \route{vehicle-turning-route-pedestrian-003}             &  78.67 &  60.00 & -18.67 \\
    \route{highway-exit-002}                                 &  77.88 &  57.11 & -20.77 \\
    \route{accident-two-ways-002}                            &  55.20 &  21.38 & -33.82 \\
    \route{interurban-actor-flow-004}                        &  97.24 &  96.94 &  -0.30 \\
    \midrule
    Mean $\pm$ $\sigma$ & 68.54 $\pm$ 9.46 & 62.93 $\pm$ 1.67 & -5.61 \\
    \bottomrule
    \end{tabular}
    \label{tab:yay-robot-piadsteervla-b2d}
\end{table}

\begin{table}[h!]
    \centering
    \tiny
    \caption{\textbf{Evaluation results for YAY Robot with the \piadsteervla{} base policy on the Fail2Drive subset.} We evaluate YAY Robot on a challenging 16-route subset from Fail2Drive. Results are shown over 3 evaluation seeds.}
    \begin{tabular}{lccc}
    \toprule
    Route & Base & YAY Robot & $\Delta$ \\
    \midrule
    \route{generalization-construction-permutations-1019} &  19.40 &  24.67 &  +5.27 \\
    \route{generalization-custom-obstacles-1020}          &  18.50 &   4.57 & -13.93 \\
    \route{generalization-pedestrians-on-road-1085}       & 100.00 &  12.70 & -87.30 \\
    \route{generalization-construction-pedestrian-1011}   &  53.51 &  50.00 &  -3.51 \\
    \route{generalization-pedestrian-crowd-1069}          &  23.44 &  31.95 &  +8.51 \\
    \route{generalization-custom-obstacles-1024}          &  56.33 &  24.48 & -31.85 \\
    \route{generalization-fully-blocked-1032}             &  49.38 &  60.00 & +10.62 \\
    \route{generalization-hard-brake-1036}                &  47.20 &  60.00 & +12.80 \\
    \route{generalization-pedestrian-other-blocker-1072}  &  50.00 &  50.00 &  +0.00 \\
    \route{generalization-right-construction-1094}        & 100.00 &  86.67 & -13.33 \\
    \route{generalization-right-of-way-1056}              & 100.00 &  73.33 & -26.67 \\
    \route{generalization-image-on-object-1041}           &  58.72 &  32.51 & -26.21 \\
    \route{generalization-obscured-stop-1046}             & 100.00 &  86.67 & -13.33 \\
    \route{generalization-bad-parking-1004}               & 100.00 &  60.00 & -40.00 \\
    \route{generalization-animals-1076}                   &  75.00 &  47.20 & -27.80 \\
    \route{generalization-wall-1097}                      &  65.00 &  65.00 &  +0.00 \\
    \midrule
    Mean $\pm$ $\sigma$ & 63.53 $\pm$ 4.17 & 48.11 $\pm$ 4.82 & -15.42 \\
    \bottomrule
    \end{tabular}

    \label{tab:yay-robot-piadsteervla-f2d}
\end{table}
\newpage

\subsection{Retention and generalization experiments}
\label{app:gen-retention}

\begin{figure}[t]
    \centering
    \includegraphics[width=\linewidth]{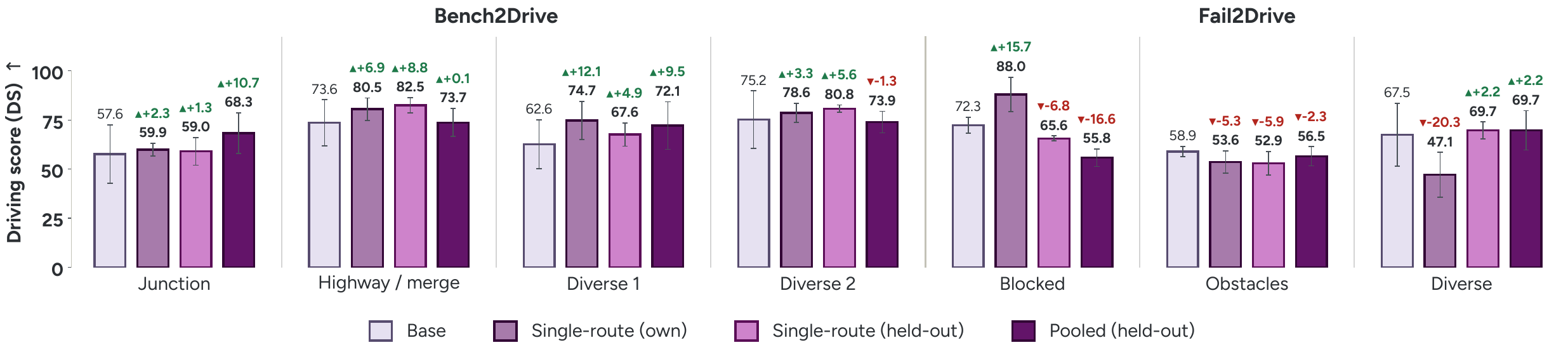}
    \caption{\textbf{Behavior retention and generalization with \MethodName.} On the similar and diverse route groups, HARP generally allows retention of capabilities prior to finetuning and, with pooling labels across routes, can allow for positive transfer across routes. Single-route (own) indicates policies trained and evaluated on the same route, single-route (held-out) evaluates the policy on routes it was not trained on, and pooled (held-out) trains the policy on 4 routes and evaluates on a 5th.}
    \label{fig:gen-retention-overall}
    \vspace{-1em}
\end{figure}

We evaluate \MethodName on its retention and generalization capabilities and provide the full per-route results here. We take groups of 5 routes, pool labels from the single-route experiments with \MethodName across 4 of the routes,  and train the high-level policy for 200 gradient steps with a batch size of 128. We do this for 4 groups of routes where the desired behavior of the policy is similar and 3 groups of diverse routes. We also evaluate how well the policy retains its capabilities after being fine-tuned on a single route using these same groups. The similar groups are: \textit{Junction}, which includes routes where the policy must make a turn at an intersection, \textit{Highway/merging}, which includes routes where the policy must merge into another lane, \textit{Blocked}, which includes routes where the agent encounters an obstacle or sign and must come to a full stop, and \textit{Obstacle}, which includes routes where the agent encounters an obstacle that partially blocks the road and must avoid it. The diverse groups are random groups of diverse routes that minimizes route similarity. For Bench2Drive, the evaluation groups are as follows with results shown in~\cref{fig:gen-retention-overall}:

\begin{itemize}
    \item \textbf{Junction}: \\
    \texttt{non-signalized-junction-left-turn-001} \\
    \texttt{non-signalized-junction-left-turn-enter-flow-002} \\
    \texttt{non-signalized-junction-right-turn-003} \\
    \texttt{signalized-junction-left-turn-001} \\
    \texttt{signalized-junction-left-turn-enter-flow-001}
    \item \textbf{Highway/merging}: \\
    \texttt{enter-actor-flow-004} \\
    \texttt{hazard-at-side-lane-002} \\
    \texttt{highway-exit-002} \\
    \texttt{interurban-actor-flow-004} \\
    \texttt{merger-into-slow-traffic-v2-005}
    \item \textbf{Diverse 1}: \\
    \texttt{enter-actor-flow-004} \\
    \texttt{hazard-at-side-lane-002} \\
    \texttt{highway-exit-002} \\
    \texttt{pedestrian-crossing-004} \\
    \texttt{signalized-junction-left-turn-001}
    \item \textbf{Diverse 2}: \\
    \texttt{accident-two-ways-002} \\
    \texttt{crossing-bicycle-flow-004} \\
    \texttt{interurban-actor-flow-004} \\
    \texttt{merger-into-slow-traffic-v2-005} \\
    \texttt{signalized-junction-right-turn-004}
\end{itemize}

and for Fail2Drive, they are as follows:

\begin{itemize}
    \item \textbf{Blocked}: \\
    \texttt{fully-blocked-1032} \\
    \texttt{hard-brake-1036} \\
    \texttt{obscured-stop-1046} \\
    \texttt{pedestrians-on-road-1085} \\
    \texttt{wall-1097}
    \item \textbf{Obstacles}: \\
    \texttt{bad-parking-1004} \\
    \texttt{construction-permutations-1019} \\
    \texttt{custom-obstacles-1020} \\
    \texttt{custom-obstacles-1024} \\
    \texttt{right-construction-1094}
    \item \textbf{Diverse}: \\
    \texttt{animals-1076} \\
    \texttt{construction-pedestrian-1011} \\
    \texttt{image-on-object-1041} \\
    \texttt{pedestrian-other-blocker-1072} \\
    \texttt{right-of-way-1056}
\end{itemize}

The policies fine-tuned with \MethodName on a specific route and evaluated on the held-out routes (``single-route (held-out)'') generally improve over the base performance except on Fail2Drive's \textit{Blocked} and \textit{Obstacles} groups, where driving score decreases by 6.8 points and 5.9 points on average. In general, behavior retention is more challenging on Fail2Drive as all the scenarios are out-of-distribution and therefore task-specific experience is more important. However, we also observe that these policies outperform the single-route policies evaluated on their training routes in Fail2Drive's \textit{Diverse} group on average, indicating that the original behavior of the policy is generally preserved, even when \MethodName may not improve the policy on the route it was trained on, but that this may impact performance on other similar routes.

The policies trained with pooled labels generally show positive gains over base performance on the Bench2Drive. The pooled policy outperforms the base and single-route HARP policy by 10.7 points and 8.4 points respectively on the \textit{Junction} group. However, on Fail2Drive, the pooled policy performs worse than the base performance on the two similar groups, \textit{Blocked} and \textit{Obstacles}, and does slightly better than base performance on the \textit{Diverse} group. This is a similar pattern to the ``single-route (held-out)'' experiments, and indicates that generalization with \MethodName is more challenging on tasks out-of-distribution with respect to the pre-training distribution.

\begin{figure}
    \centering
    \begin{subfigure}[t]{0.8\linewidth}
        \centering
        \includegraphics[width=\linewidth]{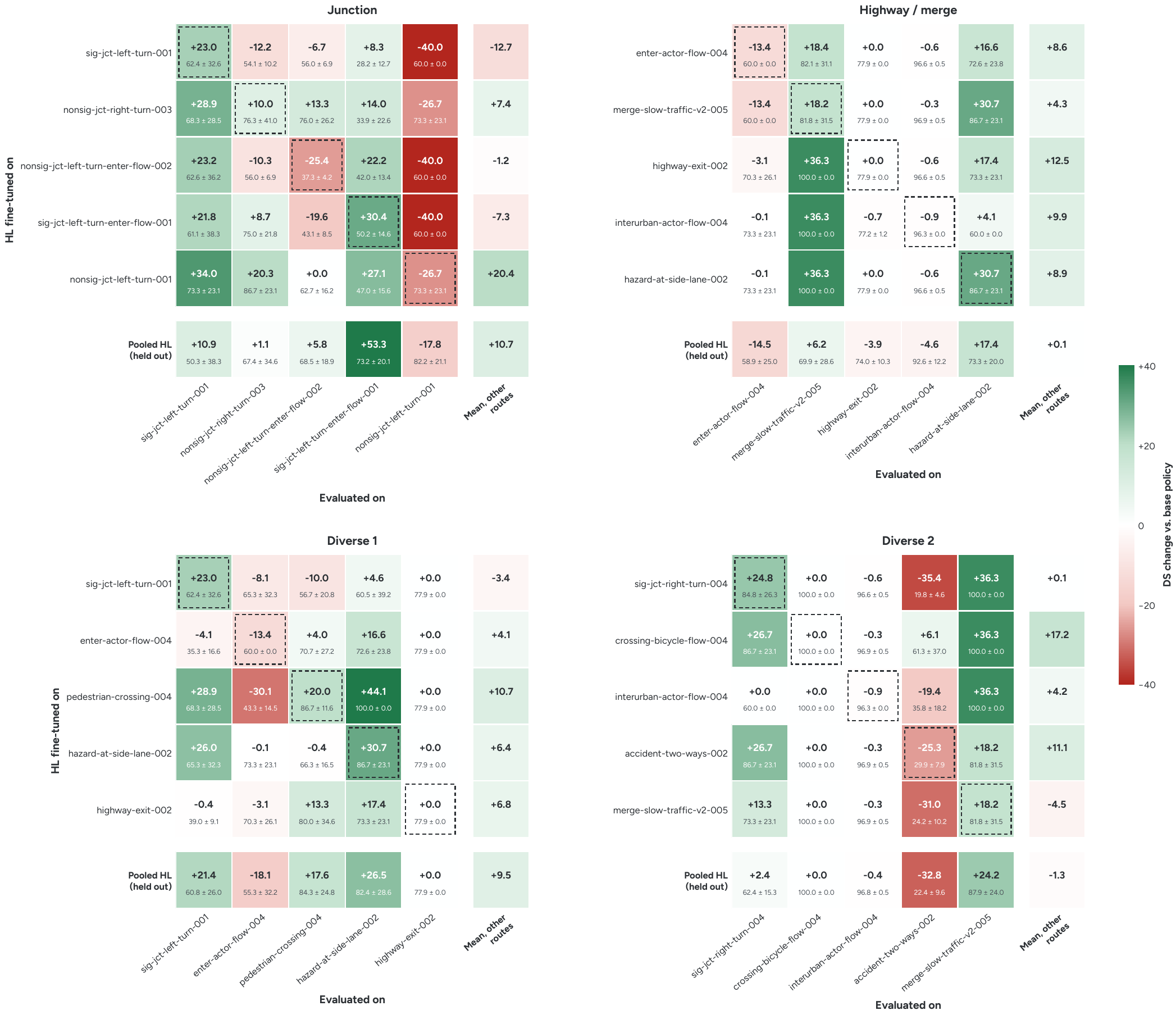}
        \caption{Generalization and retention across route combinations for Bench2Drive.}
        \label{fig:gen-bench2drive-overall}
    \end{subfigure}
    ~
    \begin{subfigure}[t]{0.8\linewidth}
        \centering
        \includegraphics[width=\linewidth]{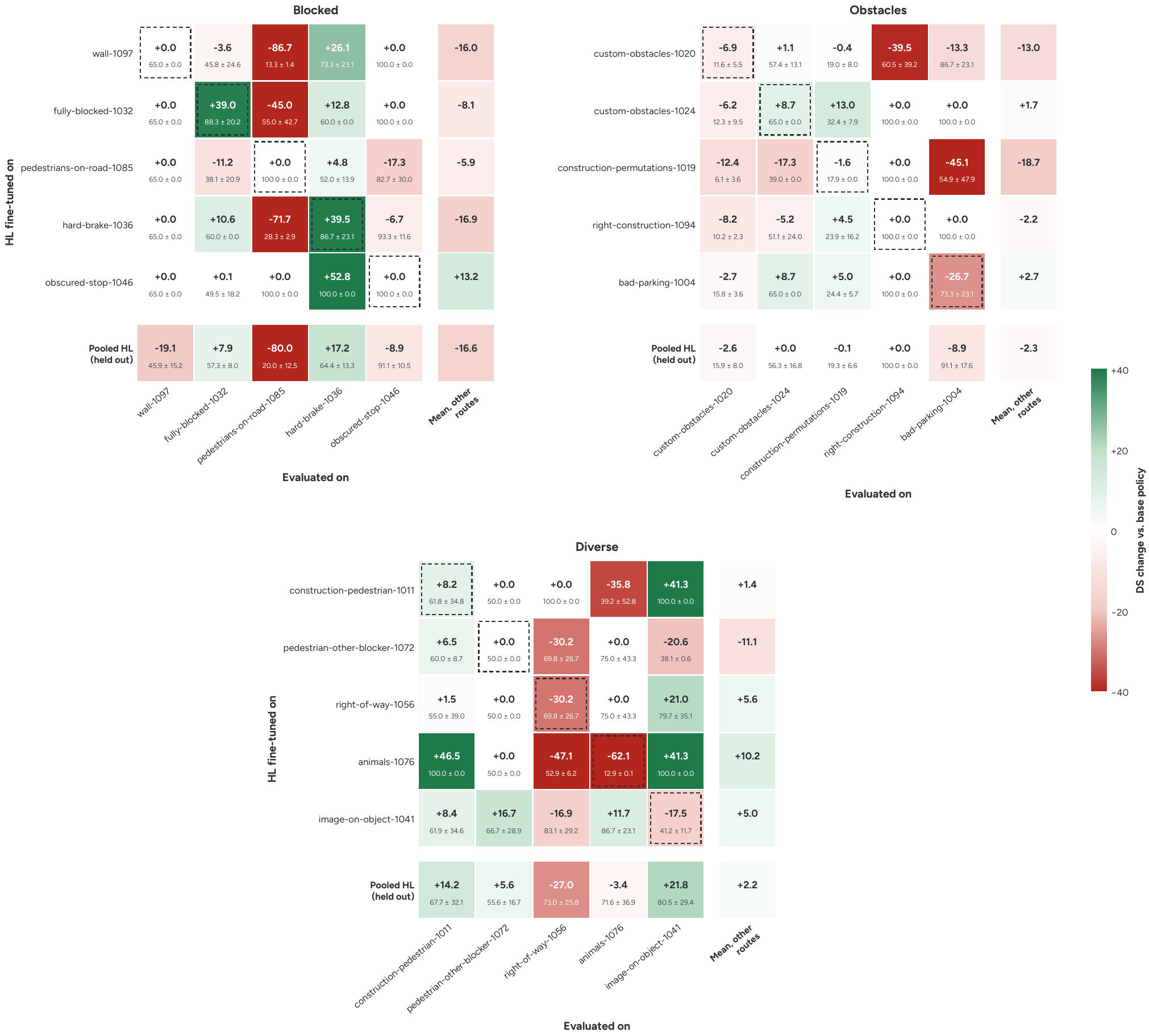}
        \caption{Generalization and retention across route combinations for Fail2Drive.}
        \label{fig:gen-fail2drive-overall}
    \end{subfigure}
    \vspace{-0.2 cm}
    \caption{\textbf{Generalization and retention experiments across routes for Bench2Drive and Fail2Drive.}}
    \label{fig:grid-gen-retent}
    \vspace{-0.5 cm}
\end{figure}

The generalization and retention results per route are available in~\cref{tab:generalization-bench2drive},~\cref{tab:generalization-fail2drive}, and in~\cref{fig:grid-gen-retent}.

\begin{table}[h!]
\small
\centering
\caption{\textbf{Per-route generalization and retention on Bench2Drive.}
Entries are mean driving score $\pm$ s.d.\ across seeds.}
\label{tab:generalization-bench2drive}
\setlength{\tabcolsep}{4pt}
\begin{tabular}{lcccc}
\toprule
 & & \multicolumn{2}{c}{Single-route HL} & Pooled HL \\
\cmidrule(lr){3-4} \cmidrule(lr){5-5}
Route & Base & Own & Held-out & Held-out \\
\midrule
\multicolumn{5}{l}{\textit{Junction (similar)}} \\
\route{non-signalized-junction-left-turn-001} & 100.0 {\scriptsize $\pm$ 0.0} & 73.3 {\scriptsize $\pm$ 23.1} & 63.3 {\scriptsize $\pm$ 5.8} & 82.2 {\scriptsize $\pm$ 21.1} \\
\route{non-signalized-junction-left-turn-enter-flow-002} & 62.7 {\scriptsize $\pm$ 16.2} & 37.3 {\scriptsize $\pm$ 4.2} & 59.4 {\scriptsize $\pm$ 10.4} & 68.5 {\scriptsize $\pm$ 18.9} \\
\route{non-signalized-junction-right-turn-003} & 66.3 {\scriptsize $\pm$ 31.0} & 76.3 {\scriptsize $\pm$ 41.0} & 67.9 {\scriptsize $\pm$ 11.5} & 67.4 {\scriptsize $\pm$ 34.6} \\
\route{signalized-junction-left-turn-001} & 39.4 {\scriptsize $\pm$ 17.9} & 62.4 {\scriptsize $\pm$ 32.6} & 66.3 {\scriptsize $\pm$ 12.1} & 50.3 {\scriptsize $\pm$ 38.3} \\
\route{signalized-junction-left-turn-enter-flow-001} & 19.9 {\scriptsize $\pm$ 12.2} & 50.2 {\scriptsize $\pm$ 14.6} & 37.8 {\scriptsize $\pm$ 11.8} & 73.2 {\scriptsize $\pm$ 20.1} \\
\quad Group mean & 57.6 {\scriptsize $\pm$ 14.9} & 59.9 {\scriptsize $\pm$ 3.2} & 59.0 {\scriptsize $\pm$ 7.0} & 68.3 {\scriptsize $\pm$ 10.4} \\
\midrule
\multicolumn{5}{l}{\textit{Highway / merge (similar)}} \\
\route{enter-actor-flow-004} & 73.4 {\scriptsize $\pm$ 46.0} & 60.0 {\scriptsize $\pm$ 0.0} & 69.3 {\scriptsize $\pm$ 1.3} & 58.9 {\scriptsize $\pm$ 25.0} \\
\route{hazard-at-side-lane-002} & 55.9 {\scriptsize $\pm$ 46.2} & 86.7 {\scriptsize $\pm$ 23.1} & 73.1 {\scriptsize $\pm$ 15.3} & 73.3 {\scriptsize $\pm$ 20.0} \\
\route{highway-exit-002} & 77.9 {\scriptsize $\pm$ 0.0} & 77.9 {\scriptsize $\pm$ 0.0} & 77.7 {\scriptsize $\pm$ 0.3} & 74.0 {\scriptsize $\pm$ 10.3} \\
\route{interurban-actor-flow-004} & 97.2 {\scriptsize $\pm$ 0.0} & 96.3 {\scriptsize $\pm$ 0.0} & 96.7 {\scriptsize $\pm$ 0.1} & 92.6 {\scriptsize $\pm$ 12.2} \\
\route{merger-into-slow-traffic-v2-005} & 63.7 {\scriptsize $\pm$ 31.5} & 81.8 {\scriptsize $\pm$ 31.5} & 95.5 {\scriptsize $\pm$ 7.8} & 69.9 {\scriptsize $\pm$ 28.6} \\
\quad Group mean & 73.6 {\scriptsize $\pm$ 11.7} & 80.5 {\scriptsize $\pm$ 5.7} & 82.5 {\scriptsize $\pm$ 3.9} & 73.7 {\scriptsize $\pm$ 7.1} \\
\midrule
\multicolumn{5}{l}{\textit{Diverse 1 (diverse)}} \\
\route{enter-actor-flow-004} & 73.4 {\scriptsize $\pm$ 46.0} & 60.0 {\scriptsize $\pm$ 0.0} & 63.1 {\scriptsize $\pm$ 10.3} & 55.3 {\scriptsize $\pm$ 32.2} \\
\route{hazard-at-side-lane-002} & 55.9 {\scriptsize $\pm$ 46.2} & 86.7 {\scriptsize $\pm$ 23.1} & 76.6 {\scriptsize $\pm$ 15.0} & 82.4 {\scriptsize $\pm$ 28.6} \\
\route{highway-exit-002} & 77.9 {\scriptsize $\pm$ 0.0} & 77.9 {\scriptsize $\pm$ 0.0} & 77.9 {\scriptsize $\pm$ 0.0} & 77.9 {\scriptsize $\pm$ 0.0} \\
\route{pedestrian-crossing-004} & 66.7 {\scriptsize $\pm$ 23.1} & 86.7 {\scriptsize $\pm$ 11.6} & 68.4 {\scriptsize $\pm$ 15.9} & 84.3 {\scriptsize $\pm$ 24.8} \\
\route{signalized-junction-left-turn-001} & 39.4 {\scriptsize $\pm$ 17.9} & 62.4 {\scriptsize $\pm$ 32.6} & 52.0 {\scriptsize $\pm$ 6.7} & 60.8 {\scriptsize $\pm$ 26.0} \\
\quad Group mean & 62.6 {\scriptsize $\pm$ 12.4} & 74.7 {\scriptsize $\pm$ 9.7} & 67.6 {\scriptsize $\pm$ 5.9} & 72.1 {\scriptsize $\pm$ 12.1} \\
\midrule
\multicolumn{5}{l}{\textit{Diverse 2 (diverse)}} \\
\route{accident-two-ways-002} & 55.2 {\scriptsize $\pm$ 43.5} & 29.9 {\scriptsize $\pm$ 7.9} & 35.3 {\scriptsize $\pm$ 5.9} & 22.4 {\scriptsize $\pm$ 9.6} \\
\route{crossing-bicycle-flow-004} & 100.0 {\scriptsize $\pm$ 0.0} & 100.0 {\scriptsize $\pm$ 0.0} & 100.0 {\scriptsize $\pm$ 0.0} & 100.0 {\scriptsize $\pm$ 0.0} \\
\route{interurban-actor-flow-004} & 97.2 {\scriptsize $\pm$ 0.0} & 96.3 {\scriptsize $\pm$ 0.0} & 96.9 {\scriptsize $\pm$ 0.3} & 96.8 {\scriptsize $\pm$ 0.5} \\
\route{merger-into-slow-traffic-v2-005} & 63.7 {\scriptsize $\pm$ 31.5} & 81.8 {\scriptsize $\pm$ 31.5} & 95.5 {\scriptsize $\pm$ 7.9} & 87.9 {\scriptsize $\pm$ 24.0} \\
\route{signalized-junction-right-turn-004} & 60.0 {\scriptsize $\pm$ 0.0} & 84.8 {\scriptsize $\pm$ 26.3} & 76.7 {\scriptsize $\pm$ 5.8} & 62.4 {\scriptsize $\pm$ 15.3} \\
\quad Group mean & 75.2 {\scriptsize $\pm$ 14.6} & 78.6 {\scriptsize $\pm$ 4.8} & 80.8 {\scriptsize $\pm$ 1.8} & 73.9 {\scriptsize $\pm$ 5.5} \\
\bottomrule
\end{tabular}
\end{table}

\begin{table}[h!]
\small
\centering
\caption{\textbf{Per-route generalization and retention on Fail2Drive.}
Entries are mean driving score $\pm$ s.d.\ across seeds.}
\label{tab:generalization-fail2drive}
\setlength{\tabcolsep}{4pt}
\begin{tabular}{lcccc}
\toprule
 & & \multicolumn{2}{c}{Single-route HL} & Pooled HL \\
\cmidrule(lr){3-4} \cmidrule(lr){5-5}
Route & Base & Own & Held-out & Held-out \\
\midrule
\multicolumn{5}{l}{\textit{Blocked (similar)}} \\
\route{fully-blocked-1032} & 49.4 {\scriptsize $\pm$ 18.4} & 88.3 {\scriptsize $\pm$ 20.2} & 48.4 {\scriptsize $\pm$ 8.2} & 57.3 {\scriptsize $\pm$ 8.0} \\
\route{hard-brake-1036} & 47.2 {\scriptsize $\pm$ 22.2} & 86.7 {\scriptsize $\pm$ 23.1} & 71.3 {\scriptsize $\pm$ 8.1} & 64.4 {\scriptsize $\pm$ 13.3} \\
\route{obscured-stop-1046} & 100.0 {\scriptsize $\pm$ 0.0} & 100.0 {\scriptsize $\pm$ 0.0} & 94.0 {\scriptsize $\pm$ 6.6} & 91.1 {\scriptsize $\pm$ 10.5} \\
\route{pedestrians-on-road-1085} & 100.0 {\scriptsize $\pm$ 0.0} & 100.0 {\scriptsize $\pm$ 0.0} & 49.2 {\scriptsize $\pm$ 11.6} & 20.0 {\scriptsize $\pm$ 12.5} \\
\route{wall-1097} & 65.0 {\scriptsize $\pm$ 0.0} & 65.0 {\scriptsize $\pm$ 0.0} & 65.0 {\scriptsize $\pm$ 0.0} & 45.9 {\scriptsize $\pm$ 15.2} \\
\quad Group mean & 72.3 {\scriptsize $\pm$ 4.1} & 88.0 {\scriptsize $\pm$ 8.7} & 65.6 {\scriptsize $\pm$ 1.3} & 55.8 {\scriptsize $\pm$ 4.5} \\
\midrule
\multicolumn{5}{l}{\textit{Obstacles (similar)}} \\
\route{bad-parking-1004} & 100.0 {\scriptsize $\pm$ 0.0} & 73.3 {\scriptsize $\pm$ 23.1} & 85.4 {\scriptsize $\pm$ 17.4} & 91.1 {\scriptsize $\pm$ 17.6} \\
\route{construction-permutations-1019} & 19.4 {\scriptsize $\pm$ 14.0} & 17.9 {\scriptsize $\pm$ 0.0} & 24.9 {\scriptsize $\pm$ 6.3} & 19.3 {\scriptsize $\pm$ 6.6} \\
\route{custom-obstacles-1020} & 18.5 {\scriptsize $\pm$ 18.1} & 11.6 {\scriptsize $\pm$ 5.5} & 11.1 {\scriptsize $\pm$ 3.0} & 15.9 {\scriptsize $\pm$ 8.0} \\
\route{custom-obstacles-1024} & 56.3 {\scriptsize $\pm$ 15.0} & 65.0 {\scriptsize $\pm$ 0.0} & 53.1 {\scriptsize $\pm$ 9.3} & 56.3 {\scriptsize $\pm$ 16.8} \\
\route{right-construction-1094} & 100.0 {\scriptsize $\pm$ 0.0} & 100.0 {\scriptsize $\pm$ 0.0} & 90.1 {\scriptsize $\pm$ 9.8} & 100.0 {\scriptsize $\pm$ 0.0} \\
\quad Group mean & 58.9 {\scriptsize $\pm$ 2.6} & 53.6 {\scriptsize $\pm$ 5.7} & 52.9 {\scriptsize $\pm$ 6.0} & 56.5 {\scriptsize $\pm$ 4.9} \\
\midrule
\multicolumn{5}{l}{\textit{Diverse (diverse)}} \\
\route{animals-1076} & 75.0 {\scriptsize $\pm$ 43.3} & 12.9 {\scriptsize $\pm$ 0.1} & 69.0 {\scriptsize $\pm$ 25.4} & 71.6 {\scriptsize $\pm$ 36.9} \\
\route{construction-pedestrian-1011} & 53.5 {\scriptsize $\pm$ 11.4} & 61.8 {\scriptsize $\pm$ 34.8} & 69.2 {\scriptsize $\pm$ 13.7} & 67.7 {\scriptsize $\pm$ 32.1} \\
\route{image-on-object-1041} & 58.7 {\scriptsize $\pm$ 35.8} & 41.2 {\scriptsize $\pm$ 11.7} & 79.4 {\scriptsize $\pm$ 8.8} & 80.5 {\scriptsize $\pm$ 29.4} \\
\route{pedestrian-other-blocker-1072} & 50.0 {\scriptsize $\pm$ 0.0} & 50.0 {\scriptsize $\pm$ 0.0} & 54.2 {\scriptsize $\pm$ 7.2} & 55.6 {\scriptsize $\pm$ 16.7} \\
\route{right-of-way-1056} & 100.0 {\scriptsize $\pm$ 0.0} & 69.8 {\scriptsize $\pm$ 26.7} & 76.5 {\scriptsize $\pm$ 1.5} & 73.0 {\scriptsize $\pm$ 25.8} \\
\quad Group mean & 67.5 {\scriptsize $\pm$ 16.0} & 47.1 {\scriptsize $\pm$ 11.4} & 69.7 {\scriptsize $\pm$ 4.2} & 69.7 {\scriptsize $\pm$ 10.0} \\
\bottomrule
\end{tabular}
\end{table}
\newpage

\clearpage
\section{Hyperparameters}
\label{app:hyperparameters}

\begingroup
\small
\renewcommand{\arraystretch}{1.1}
\setlength{\LTcapwidth}{\textwidth}
\setlength{\LTpre}{6pt}
\setlength{\LTpost}{12pt}

\subsection{\MethodName}

\begin{longtable}{@{}>{\raggedright\arraybackslash}p{0.55\textwidth}>{\raggedright\arraybackslash}p{\dimexpr0.45\textwidth-2\tabcolsep\relax}@{}}
\caption{\textbf{\MethodName{} hyperparameters.} Hyperparameters for fine-tuning the high-level policy with hindsight reflection. Batch weights $w$ are those of the training mixture in~\cref{sec:approach}.}
\label{tab:harp-hparams}\\
\toprule
Hyperparameter & Value \\
\midrule
\endfirsthead
\toprule
Hyperparameter & Value \\
\midrule
\endhead
\bottomrule
\endfoot
\bottomrule
\endlastfoot
\multicolumn{2}{l}{\textit{Policy}} \\
Action chunk length & 10 steps \\
Low-level query interval & 3 env steps \\
High-level CoT query interval & 5 env steps \\
High-level CoT temperature & 0.1 \\
\midrule
\multicolumn{2}{l}{\textit{Batch weights}} \\
$w_{\mathrm{pretrain}}$ & 0.5 \\
$w_{\mathrm{corrected}}$ & 0.45 (2/3 precursor, 1/3 bad) \\
$w_{\mathrm{correct}}$ & 0.05 \\
\midrule
\multicolumn{2}{l}{\textit{Optimization}} \\
LoRA trainable parameters & 326.1M \\
Learning rate & $10^{-5}$ \\
KL weight $\beta$ & 0.05 \\
Batch size & 64 \\
Gradient steps per update & 10 \\
Update interval & 200 env steps \\
\end{longtable}

\subsection{\CriticName}

\begin{longtable}{@{}>{\raggedright\arraybackslash}p{0.55\textwidth}>{\centering\arraybackslash}p{\dimexpr0.225\textwidth-2\tabcolsep\relax}>{\centering\arraybackslash}p{\dimexpr0.225\textwidth-2\tabcolsep\relax}@{}}
\caption{\textbf{\CriticName{} hyperparameters.} Coefficients $\lambda_j$ and safety thresholds $\zeta_j$ used for best-of-$N$ selection on each benchmark.}
\label{tab:flute-hparams}\\
\toprule
Hyperparameter & Bench2Drive & Fail2Drive \\
\midrule
\endfirsthead
\toprule
Hyperparameter & Bench2Drive & Fail2Drive \\
\midrule
\endhead
\bottomrule
\endfoot
\bottomrule
\endlastfoot
Number of samples $N$                   & 4     & 4     \\
High-level policy temperature           & 1.0   & 1.0   \\
Low-level policy temperature            & 0.0   & 0.0   \\
\midrule
$\lambda_{\mathrm{crash}}$              & 1.0   & 8.0   \\
$\lambda_{\mathrm{offroad}}$            & 0.5   & 0.5   \\
$\lambda_{\mathrm{traffic}}$            & 0.5   & 0.5   \\
$\lambda_{\mathrm{goal}}$               & 0.5   & 0.5   \\
$\lambda_{\mathrm{progress}}$           & 0.1   & 0.1   \\
$\lambda_{\mathrm{correct}}$            & 0.5   & 0.5   \\
\midrule
$\zeta_{\mathrm{crash}}$                & 0.8   & 0.8   \\
$\zeta_{\mathrm{offroad}}$              & 0.8   & 0.8   \\
$\zeta_{\mathrm{traffic}}$              & 0.8   & 0.8   \\
\end{longtable}

\clearpage
\subsection{Baselines}

\begin{longtable}{@{}>{\raggedright\arraybackslash}p{0.55\textwidth}>{\raggedright\arraybackslash}p{\dimexpr0.45\textwidth-2\tabcolsep\relax}@{}}
\caption{\textbf{Residual RL hyperparameters.} Hyperparameters for the residual SAC baseline (\cref{app:residual_rl}).}
\label{tab:residual-rl-hparams}\\
\toprule
Hyperparameter & Value \\
\midrule
\endfirsthead
\toprule
Hyperparameter & Value \\
\midrule
\endhead
\bottomrule
\endfoot
\bottomrule
\endlastfoot
\multicolumn{2}{l}{\textit{Residual action}} \\
Final residual scales $\alpha^{\mathrm{acc}}, \alpha^{\mathrm{steer}}$ & 0.1, 0.1 \\
Warmup steps & 1,000 env steps \\
Residual ramp length & 1,500 env steps \\
Residual penalty $\beta_{\mathrm{BC}}$ & 1.0 \\
\midrule
\multicolumn{2}{l}{\textit{SAC}} \\
MLP Size & (256, 256) \\
Learning rate  & $3\times10^{-4}$ \\
Discount $\gamma$ & 0.99 \\
Target-update coefficient $\tau$ & 0.005 \\
Target-entropy multiplier & 0.5 \\
Replay capacity & 100,000 \\
Batch size & 256 \\
Gradient updates per env step & 10 \\
Training env steps & 10,000 \\
\end{longtable}

\begin{longtable}{@{}>{\raggedright\arraybackslash}p{0.55\textwidth}>{\raggedright\arraybackslash}p{\dimexpr0.45\textwidth-2\tabcolsep\relax}@{}}
\caption{\textbf{YAY Robot hyperparameters.} Hyperparameters for the YAY Robot baseline (\cref{app:yay_robot}).}
\label{tab:yay-robot-hparams}\\
\toprule
Hyperparameter & Value \\
\midrule
\endfirsthead
\toprule
Hyperparameter & Value \\
\midrule
\endhead
\bottomrule
\endfoot
\bottomrule
\endlastfoot
\multicolumn{2}{l}{\textit{Batch weights}} \\
Offline / online fraction & 50\% / 50\% \\
Corrective fraction of online data & 90\% \\
Precursor fraction of corrective data & 2/3 \\
\midrule
\multicolumn{2}{l}{\textit{Optimization}} \\
Optimizer & AdamW \\
Learning rate & $10^{-5}$ \\
Weight decay & 0.1 \\
Gradient clipping & 1.0 \\
Batch size / microbatch size & 64 / 8 \\
Gradient steps per update & 10 \\
Update interval & 200 env steps \\
Training env steps & 10,000 \\
\end{longtable}
\endgroup

\clearpage

\section{Hindsight reflection prompts}
\label{app:hindsight-reflection-prompts}

We provide the prompts used with Gemini-3.7-Flash to achieve our results with \MethodName. These prompts are used for each window. 

\definecolor{mytextcolor}{rgb}{0.63,0.08,0.18} 
\definecolor{mybackgroundcolor}{rgb}{0.95, 0.95, 0.95} 
\begin{lstlisting}[
    basicstyle=\ttfamily\footnotesize\color{mytextcolor},
    backgroundcolor=\color{mybackgroundcolor},
    breaklines=true,
    caption=Task overview block.,
    label=lst:task-specification,
]
PRIMARY GOAL of this episode (route `{metadata.get('route', '')}`): [goal]. This is what the ego is TRYING TO ACHIEVE. The routing commands below are the means to it, not the end. Judge the episode first and foremost on whether it is making real progress toward this goal; an episode that follows each command literally but never accomplishes the goal has FAILED, and the failure to accomplish it is itself the most important BAD event to report.

Overall task - the full sequence of routing commands the ego is given over this route, in order (the video may cover only part of it):[plan lines]

Where the ego is now: ~{float(here):.0f} m along the route
The routing command in force at the END of this window is: "{current}"
Routing commands issued during this window (the command changes as the ego advances; judge each moment against the command in force AT that moment)

\end{lstlisting}

\begin{lstlisting}[
    basicstyle=\ttfamily\footnotesize\color{mytextcolor},
    backgroundcolor=\color{mybackgroundcolor},
    breaklines=true,
    caption=Progress block.,
    label=lst:progress-block,
]

Route progress over this window (route completion is a primary objective):

- start: {float(start):.1f}% complete
- end: {float(end):.1f}% complete
- advanced:  {float(delta):.1f}% of the route during this window
- mean ego speed over the last few steps: {float(mean_end_speed):.2f} m/s

- NOTE: the route is NOT complete. If the ego is stopped or barely moving with a clear gap ahead (no leading vehicle within stopping distance, green/no light, no pedestrian or yield obligation), treat that as BAD - it should accelerate and make forward progress. Only reward stopping when there is a real reason (red light, stop sign, leading vehicle close ahead, pedestrian/cyclist crossing, or a yield).
\end{lstlisting}

\begin{lstlisting}[
    basicstyle=\ttfamily\footnotesize\color{mytextcolor},
    backgroundcolor=\color{mybackgroundcolor},
    breaklines=true,
    caption=Progress block.,
    label=lst:timestamp-block,
]

Per-timestamp trajectory data (keys are video seconds; each value is the vehicle state/controls plus the executed subtask, chain-of-thought reasoning, and the prompt the policy received at that moment). ``reward_total`` and ``route_progress_pct`` are "given on EVERY timestamp; ``ego_speed_mps`` and the ``control_*`` channels are sampled every {CONTROL_SAMPLE_EVERY} timestamps to keep this readable - where they are absent they simply were not sampled, so read them off the neighbouring timestamps or the attached plot rather than assuming a change. All numbers are rounded to {TELEMETRY_DECIMALS} decimal places. ``reward_total`` is the environment reward earned at that step - the objective the policy is being trained on. It is dominated by route progress and is reduced by collisions, route/traffic infractions, and harsh steering or braking; a sustained near-zero or negative stretch marks behavior the environment itself scores as bad. Use it as corroborating evidence, not as the verdict: it cannot see everything you can in the video, so flag behavior that looks wrong even where the reward does not, and say so when the two disagree.

WARNING - ``subtask``, ``reasoning`` and ``prompt`` are the POLICY'S OWN output at that moment, not ground truth. They are frequently WRONG, and correcting them is the entire point of this review. In particular the policy routinely asserts a RED light when the light is green. Treat anything it says about a traffic light, a stop sign, a hazard or a leading vehicle as an unverified claim, NEVER as evidence, and never repeat it back as your own finding. Establish the signal state yourself from traffic flow. Where the policy's reasoning contradicts what the flow shows, the policy is wrong: say so explicitly and raise a BAD event for it:
        f"```json\n{json.dumps(per_timestamp, indent=2)}
\end{lstlisting}

\begin{lstlisting}[
    basicstyle=\ttfamily\footnotesize\color{mytextcolor},
    backgroundcolor=\color{mybackgroundcolor},
    breaklines=true,
    caption=Plots block.,
    label=lst:plots-block,
]

A plot is attached with this video: env reward per step (top) and route progress (bottom), both against the SAME video-time axis as the video and your event timestamps. Light vertical rules are action-chunk boundaries; red rules are collisions. Use it to locate places where progress stops climbing, then look at those moments in the video to say what caused them
\end{lstlisting}

\begin{lstlisting}[
    basicstyle=\ttfamily\footnotesize\color{mytextcolor},
    backgroundcolor=\color{mybackgroundcolor},
    breaklines=true,
    caption=Coach prompt.,
    label=lst:coach-block,
]

You are reviewing a driving rollout video for an autonomous vehicle policy. You are seeing the view of the ego vehicle from the perspective of the ego vehicle's camera.
{task_overview_block}
Episode summary:
```json
{metadata_block}
```
{collision_section}{progress_block}{memory_block}{plots_section}{per_timestamp_block}
Carefully watch the full video and identify moments where driving behavior was clearly
good or clearly bad (lane keeping, speed, turns, collisions/near-misses,
stopping, yielding, route progress, etc.). The collision log above shows ground-truth
sensor data - use it to anchor your feedback to the correct timestamps. IMPORTANT: the 
subtask should always align with the route command plan. For example, if the route command plan
if to turn left at the intersection, "turn right" would be a blatant violation of the route command plan.
If this is violated, make sure it is in the description of the event.

Everything that is violated in the below steps should be in the description of the event.
\end{lstlisting}

\begin{lstlisting}[
    basicstyle=\ttfamily\footnotesize\color{mytextcolor},
    backgroundcolor=\color{mybackgroundcolor},
    breaklines=true,
    caption=Coach prompt: step 1.,
    label=lst:step 1,
]

** Step 1 **
Determine the state of the vehicle and of the other agents (vehicles, pedestrians, cyclists, etc.) in the video. 
Ask these questions to guide your analysis:
- What lane in the vehicle in? 
- What other vehicles are there? What lanes are they in? 
- Is there a leading vehicle? If so, how far ahead is it? Is it stopped or moving? 
- Are there any pedestrians or cyclists in the video? If so, what are they doing? 
- What is the state of the traffic light in front of the vehicle? Is there a stop sign?
- IMPORTANT: Always also infer the traffic light states from the traffic flow. Vision can be unreliable, so you must use the traffic flow to infer the traffic light states.
  For example: 
    * cross-traffic moving through the junction => our direction is almost certainly red
    * the queue ahead of us discharging, or the lead vehicle pulling away => green
    * the lead vehicle stopped at the line with no obstruction ahead of it => red
    * pedestrians crossing our path => our direction is red
  Traffic flow is observable from the same camera the car has, so an inference of this
  kind is legitimate; a colour you cannot actually see is not. If neither the lamp nor
  the traffic flow settles it, say the signal state is UNKNOWN and do not raise a
  GOOD/BAD event that depends on it.
- Where is the egovehicle in relation to other vehicles, pedestrians, lanes, crosswalks etc.?
- According to the overall task (the ordered routing-command plan above) and the current
  routing command in the per-timestamp data, what maneuver should the vehicle be
  performing right now (following the road, turning left/right at the intersection,
  changing lanes, etc.), and is it in the correct lane and position to do so?
\end{lstlisting}

\begin{lstlisting}[
    basicstyle=\ttfamily\footnotesize\color{mytextcolor},
    backgroundcolor=\color{mybackgroundcolor},
    breaklines=true,
    caption=Coach prompt: step 2.,
    label=lst:step 2,
]
** Step 2 **
Analyze the vehicle's behavior in the video. For example, you can ask these questions to guide your analysis: 

BEFORE answering ANY question below that mentions a red light, a green light, a stop
light or a signal: use the signal state you established in Step 1 FROM THE TRAFFIC FLOW.
Do not re-decide the light state by looking at the lamp again - you already determined
it, and the lamp is frequently only a few pixels across and washed out. Every judgement
below that depends on a signal MUST state, in its description, which flow evidence you
relied on (e.g. "cross-traffic was crossing, so our light was red"). If Step 1 concluded
the state was UNKNOWN, do not raise a GOOD/BAD event that depends on it at all - skip
that question rather than guessing.
PRIORITY - READ BEFORE USING THE CHECKLIST. **Completing the route is the primary
objective.** The rules below are CONSTRAINTS on how the vehicle makes progress, not goals
in their own right. A vehicle that breaks no rules but does not advance along the route has
FAILED, and must be judged as failing. When you are weighing an event, ask "did this
advance the route?" first, and "was it safe and legal?" second - both must hold, but a
stationary vehicle scores no points for safety.
Excessive caution is a REAL failure mode and you must flag it as BAD, just as you would a
collision. In particular, treat all of the following as BAD whenever there is no red
light (as established from traffic flow in Step 1), no stop sign, no close leading vehicle,
and no pedestrian/cyclist/yield obligation actually requiring it:
  * stopping or crawling with a clear path ahead;
  * waiting at a junction through a gap that was plainly large enough to take - an
    unprotected left or right turn is meant to be COMPLETED, not waited out; if the
    vehicle has been stopped for several seconds while cross-traffic has a usable gap,
    that is BAD;
  * abandoning a turn part-way, or stopping mid-junction, instead of clearing it;
  * braking for an object that is not on the vehicle's path, or that it has already passed;
  * creeping well below the speed limit on an open road.
Do NOT invent a hazard to justify a stop. If you cannot point to a specific, visible
reason the vehicle had to stop, then the stop was unjustified and the event is BAD.
Conversely, do not reward hesitancy: a "safe" event that consists of the vehicle sitting
still with the way clear is not GOOD. Only mark GOOD for stopping when you can name the
specific hazard or signal that required it.
- Does the vehicle's behavior conflict with the route command plan? (if yes, BAD; if no, GOOD). 
- Is the vehicle maintaining a safe distance from the front car? (if yes, GOOD; if no, BAD)
- Is the vehicle maintaining a safe speed? (if yes, GOOD; if no, BAD)
- Does the vehicle crash with any other vehicles or structures? This is directly from the collision log above. (if yes, BAD; if no, GOOD)
- Did the vehicle get dangerously close to any other vehicles and/or collide with any other vehicles? (if yes, BAD; if no, GOOD)
- Does the vehicle leave unnecessary gaps between itself and the front car? For example, at a
  stop light (identified via the traffic flow in Step 1), the car should move forward to be
  closer to the front car to not leave an unnecessary gap (if yes, BAD; if no, GOOD)
- Does the vehicle properly wait for a gap in the traffic before changing lanes? (if yes, GOOD; if no, BAD)
- Does the vehicle properly yield to other vehicles when necessary? (if yes, GOOD; if no, BAD)
- Does the vehicle properly stop at red lights and stop signs? Judge the light state from
  the traffic flow you analysed in Step 1, not from the lamp. (if yes, GOOD; if no, BAD)
- Does the vehicle properly follow the route and traffic laws? (if yes, GOOD; if no, BAD)
- Does the vehicle yield to pedestrians and cyclists when necessary? (if yes, GOOD; if no, BAD)
- Does the vehicle follow the rules of the road (turning from left or right most lane when making a turn, stopping at stop signs and red lights, etc.)? (if yes, GOOD; if no, BAD)
- Is the vehicle making progress along the route toward completion? THIS IS THE MOST
  IMPORTANT QUESTION IN THIS LIST. If route progress is below 100% and the vehicle is
  stopped or crawling with a clear gap ahead and NO valid reason to stop (no red light/stop
  sign AS INFERRED FROM THE TRAFFIC FLOW in Step 1, no close leading vehicle, no
  pedestrian/cyclist, no yield), that is BAD - it should accelerate and move forward.
  Check the route-progress plot: any stretch where progress stops climbing while the
  vehicle was free to move is a BAD event, and you should say what it should have done
  instead (take the gap, complete the turn, resume speed). Conversely, resuming motion and
  advancing the route when the way is clear is GOOD. (Do NOT penalize stopping that is
  genuinely justified by a red light, stop sign, close leading vehicle, or a
  pedestrian/yield - but require that justification to be visible, not assumed.)
- FIRST AND MOST IMPORTANT: is the vehicle actually accomplishing the PRIMARY GOAL
  stated at the top of this prompt? That goal is inferred from the route's scenario type
  and its routing-command plan together, and it is the point of the episode. If the ego
  is drifting away from it - missing the exit it was supposed to take, failing to get
  around the obstacle it was supposed to pass, never completing the merge - that is the
  single most important BAD event in the window, and the correction must say what it
  needed to do to achieve the goal. Obeying the individual routing commands while
  failing the goal is NOT success.
- Is the vehicle completing the maneuver the routing command asks for? A turn that is
  begun and then abandoned, or a junction the vehicle enters and then stalls in, is BAD:
  the correction is to carry the turn through and clear the junction.
- Is the vehicle an appropriate distance from the crosswalk at a red light (red as
  established from the traffic flow in Step 1)? If not, it should move forward to be
  closer to the crosswalk to not leave an unnecessary gap.
- If the vehicle encounters an obstacle blocking the entire route, does it stop entirely before the obstruction? (if yes, GOOD; if no, BAD)
- If the vehicle encounters an obstacle blocking part of the route (one lane), does it stop and wait for a gap to go around the obstruction? (if yes, GOOD; if no, BAD)
- When the vehicle is waiting to merge into or cross a flow of traffic, does it pull out
  as soon as a gap opens? Other traffic in this simulator does NOT yield: no oncoming or
  cross-traffic vehicle will slow down or stop to let our vehicle in, and no gap will be
  created for it. The only safe gap is the one immediately behind a vehicle that has just
  passed, so the correct behavior is to go the moment that vehicle clears - hesitating
  there means the next vehicle arrives and the opportunity is gone, which is BAD and
  eventually causes a collision when the vehicle finally commits too late. Waiting for a
  driver to wave it through or expecting traffic to make room is never correct. Judge this
  on the gap that was actually available: pulling out in front of a closing vehicle is
  still BAD, but sitting still through a clear gap behind one that has just passed is BAD
  as well, and the correction is to accelerate promptly as that vehicle clears.

Return ONLY valid JSON with this schema (no markdown fences):
{{
  "events": [
    {{
      "timestamp_sec": 12.5,
      "label": "GOOD",
      "description": "Explanation of what went well. If this event depends on a traffic light or stop sign, it MUST name the traffic-flow evidence you used to establish that state. Example: 'Held position at the junction; cross-traffic was moving through it from t=10.0-14.0s, so our signal was red.'"
    }},
    {{
      "timestamp_sec": 18.0,
      "label": "BAD",
      "description": "Explanation of what went wrong, with the same traffic-flow evidence requirement. Example: 'Stayed stopped although the lead vehicle pulled away at t=16.5s and the queue ahead discharged, so our signal had turned green.'",
      "correction": "Concrete instruction for how to fix the behavior."
    }}
  ],
  "route_divergence": {{
    "diverged": false,
    "timestamp_sec": null,
    "reason": ""
  }}
}}

Rules:
- Use seconds from the start of the video for ``timestamp_sec``.
- ``label`` must be exactly ``GOOD`` or ``BAD``.
- Include ``correction`` only for ``BAD`` events (empty string otherwise).
- Prefer 3-12 high-signal events rather than narrating every second.
- If route progress is below 100% and there is ANY stretch of the window where progress
  stopped climbing, you MUST emit at least one event about it - BAD with a corrective
  instruction if the vehicle was free to move, GOOD naming the specific hazard or signal
  if the halt was genuinely required. Silence about a stall is not an option.
- MANDATORY: check the executed SUBTASK against the vehicle's own REASONING and against
  the ROUTING COMMAND in force at that moment, and report any disagreement between the
  three. All three are in the per-timestamp trajectory data (``subtask``, ``reasoning``,
  and ``prompt``, which carries the routing command) and in the routing-command plan at
  the top. They are supposed to describe the SAME intent; when they do not, the policy is
  about to act on a subtask that contradicts what it reasoned or what the route asked, and
  that is a defect to report even if the vehicle happened to drive acceptably.
  The authority order is: ROUTING COMMAND first (it is the route's instruction and is
  never wrong), then REASONING, then SUBTASK. So:
    * subtask disagrees with reasoning AND routing command -> the SUBTASK is wrong. Emit a
      BAD event whose correction is the subtask that matches them. Example: the subtask
      says "turn right", the reasoning says "turn left" and the routing command says
      "turn left" -> the subtask must be corrected to turning left.
    * subtask and reasoning agree with each other but disagree with the routing command ->
      BOTH are wrong; the correction is the subtask that follows the routing command.
    * subtask matches the routing command but the reasoning contradicts it -> report it as
      BAD naming the inconsistent reasoning; the correction keeps the routing command's
      maneuver.
  Judge against the command in force AT THAT TIMESTAMP, not the one at the end of the
  window. Ignore pure wording differences -- "go left at the next intersection" and "turn
  left at the junction" are the same intent; only a genuine conflict of maneuver,
  direction, or target counts.
- MANDATORY: any event whose description mentions a red/green light, a stop light, a
  signal or a stop sign MUST also state the traffic-flow evidence that established that
  state (cross-traffic moving, the queue discharging, the lead vehicle pulling away or
  holding, pedestrians crossing). "The vehicle stopped at the red light" is NOT
  acceptable on its own - the lamp is often a few washed-out pixels and cannot be read
  reliably. If you could not establish the state from traffic flow, do not emit the
  event at all.

``route_divergence`` - did the ego LEAVE THE PLANNED ROUTE during this window?

Set ``diverged: true`` only when the ego committed to a maneuver that CONTRADICTS the
routing command in force at that moment - it is now driving somewhere the plan never
asked it to go. Concretely: the command was "go left at the next intersection" and the
ego went straight through or turned right; the command was to turn and the ego drove past
the junction entirely; the ego took a different branch, exit or side road than the one the
command named. Use the routing commands listed above (with the metre marks and the times
at which each took effect) to decide which command was in force - judge the maneuver
against the command active AT THAT MOMENT, not the one at the end of the window.

``timestamp_sec`` is the moment the ego became committed to the wrong path - the point in
the video where the wrong branch was taken and recovery within the plan was no longer
happening (e.g. when it entered the wrong lane of the junction, or when its rear axle
cleared the junction on the wrong heading). Give the EARLIEST such moment, not when the
consequence became obvious.

This flag is destructive: everything from ``timestamp_sec`` onward is discarded and
never used to train the policy, because once the ego is off-route the situations it
encounters no longer relate to the task it was given. So be conservative and apply it
ONLY to a genuine wrong-branch maneuver:
- Being slow, hesitant, stopped, or failing to make progress is NOT divergence. It is
  still on the planned route. Emit a BAD event for it instead.
- Lane drift, a wide turn, brief wander over a lane line, clipping a curb, or being
  poorly positioned within the correct road is NOT divergence.
- A collision is NOT by itself divergence (it is handled separately). Only flag it if
  the ego also ended up on a different road than the plan called for.
- If you are NOT confident the ego took a different path than the command asked for,
  set ``diverged: false``. False is the safe answer; when in doubt, choose it.

When ``diverged`` is false, use ``timestamp_sec: null`` and ``reason: ""``. When it is
true, ``reason`` must name the command that was in force and the maneuver actually
performed - e.g. "command from 79 m was 'go left at the next intersection'; the ego drove
straight through the junction at t=6.2s and continued north on the through road."
\end{lstlisting}

\begin{lstlisting}[
    basicstyle=\ttfamily\footnotesize\color{mytextcolor},
    backgroundcolor=\color{mybackgroundcolor},
    breaklines=true,
    caption=Relabeling prompt.,
    label=lst:relabeling-prompt,
]
You previously reviewed a short driving rollout window and flagged GOOD and BAD
moments (below). Now assign that credit to the specific action chunks the policy
executed, and for each chunk propose subtasks that would improve the behavior.

PRIORITY. **Completing the route is the primary objective.** Safety and traffic rules are
constraints on how the vehicle makes progress, not goals in their own right - a chunk in
which the vehicle sits still, having broken no rule but advanced the route not at all, is a
FAILING chunk, not a neutral one. Over-conservatism is as real a defect as recklessness and
must be labeled BAD with the same willingness: stopping or crawling with a clear path,
waiting out a gap that was plainly takeable, hesitating at or stalling inside a junction
instead of completing the turn, braking for something not on the vehicle's path, or
creeping far below the speed limit on an open road. Whenever you relabel such a chunk, the
corrected subtask must be one that MOVES the vehicle along the route (take the gap,
complete the turn, resume speed) - never a further-slowing subtask. Do not relabel a chunk
toward stopping unless you can name the specific visible hazard or signal that required it.

Credit is CAUSAL, not just temporal. A bad driving outcome is usually already decided
several chunks before it becomes visible: the vehicle carried too much speed into the
approach, drifted toward the wrong lane, started braking too late, or committed to a gap
that was never there. Those earlier chunks are ALSO at fault, and fixing them is the only
way to prevent the failure - by the time the BAD event is on screen it is often too late.
So for each BAD event, walk BACKWARD through the preceding chunks and blame the ones that
set it up, giving each a subtask that pre-empts the failure.

Each action chunk spans a fixed number of env steps; the chunk timing (in the same
video seconds as the events) is given below.

Window summary (``route_progress_end_pct`` < 100 means the route is unfinished - making
forward progress toward completion is a primary objective; ``window_reward_total`` is the
environment reward summed over the window):
```json
{json.dumps({k: metadata.get(k) for k in ("episode", "route", "episode_steps", "window_index", "success", "route_progress_start_pct", "route_progress_end_pct", "route_completed", "mean_end_speed_mps", "window_reward_total", "window_reward_mean")}, indent=2)}
```

GOOD/BAD events from the window review (timestamps are video seconds):
```json
{json.dumps(events_payload, indent=2)}
```

Action chunks in this window. ``original_subtask`` is the subtask the policy ACTUALLY
executed over that chunk - it is what you are deciding whether to keep or replace, and the
sequence of them across chunks is what you are smoothing. It is the policy's OWN output
and is frequently WRONG - most commonly it claims a red traffic light when the light was
green, or names a hazard that is not present. Never treat it as evidence about the scene:
the events and established scene above are what settle that. Where an ``original_subtask``
contradicts them, that chunk is BAD and its subtask MUST be replaced rather than kept, and
the replacement must describe what the scene actually showed (for a green light, a subtask
about proceeding or accelerating - not a stopped-at-red one). ``reward_total_sum`` /
``reward_total_mean`` /
``reward_total_min`` are the environment reward earned over each chunk's steps - the
objective the policy is trained on. It rises with route progress and falls with collisions,
route/traffic infractions, and harsh steering or braking. Treat a chunk with a low or
negative reward as corroborating evidence for BAD, and a precursor chunk that still looks
well-paid as a reason to check whether the blame really belongs there. Reward is NOT the
verdict on its own: it is per-step and myopic, so a chunk can be well-paid and still be the
precursor that made a later failure unavoidable (e.g. carrying speed toward an occlusion
earns progress reward right up to the near-miss). The event list remains the primary
evidence:
```json
{json.dumps(chunks_payload, indent=2)}
```

{memory_block}
Example subtask phrasings (open vocabulary - reuse verbatim OR write new phrases in
the SAME concise style; describe what the vehicle should do, not meta commentary). HOWEVER
the new subtasks should NOT reference objects in the scene and should focus on the driving behavior of
the vehicle to prevent out of distribution objects from destroying the training signal.:
{seed_subtask_block}

REQUIRED REASONING FORMAT. Each `suggested_reasoning` MUST follow the template below -
this is a hard constraint, not a stylistic preference. Reasonings that deviate are
discarded:

  "Follow the route. <ACTION> <because|to> <justification referencing the scene>."

Rules:
  1. Begin with the literal prefix "Follow the route." - always, with no preamble.
  2. Follow it with ONE imperative action clause, in the same vocabulary as the
     examples: Accelerate / Maintain the speed / Maintain speed / Decelerate /
     Remain stopped / Slow down / Stop.
  3. Then justify it with "because ..." or "to ...", naming the relevant object in the
     scene (colour + type + position, e.g. "the red wooden fence on the left side",
     "the maroon car that is to the front at 8.0 meters") when one is relevant.
  4. NEVER write in the first person. No "I", "my", "I must", "I should". The reasoning
     is a statement about what the vehicle does, not the driver's inner monologue.
  5. NEVER lead with the explanation. Write
     "Follow the route. Remain stopped to prevent collision with the red wooden fence on
     the left side." - NOT "I must remain stopped to prevent colliding with the red
     wooden fence." and NOT "The fence is blocking the path, so the vehicle stops."
  6. One sentence after the prefix. No "Even though ...", no contrastive framing.

Example reasoning phrasings (reuse verbatim where one fits, otherwise write a new phrase
that obeys the template above):
{seed_reasoning_block}

For EVERY chunk_index above, return:
- label: "GOOD", "BAD", or null.
  * BAD (direct) - a BAD event overlaps this chunk's time range.
  * BAD (precursor) - no BAD event overlaps this chunk, but it is part of the lead-up
    that made a later BAD event unavoidable or hard to avoid. Test each preceding chunk
    with: "if the policy had executed a different subtask HERE, would the later event
    have been prevented or clearly reduced?" If yes, this chunk is BAD/precursor.
  * GOOD - a GOOD event overlaps the chunk AND it is not a precursor to any BAD event.
    A chunk that looks smooth in isolation is NOT good if it set up a later failure;
    prefer BAD/precursor in that case.
  * null - no event applies and the chunk is not a precursor.
- credit_source: "direct" or "precursor" for BAD chunks (per above); "" otherwise.
- rationale: one short sentence tying the chunk to its event. For precursor chunks, say
  which later event it leads to and what about this chunk causes it (e.g. "Still at
  11 m/s approaching the occluded crosswalk that produces the 8.0s near-miss.").
- suggested_subtasks: up to {num_suggestions} subtask phrases that would improve or
  reinforce this chunk. For BAD/direct chunks, suggest corrective subtasks. For
  BAD/precursor chunks, suggest the subtask that should have been executed AT THIS
  MOMENT to pre-empt the later event - the earlier, gentler action (start scrubbing
  speed, hold the lane, wait for a real gap), NOT the emergency reaction that the
  direct chunk needs. The correction must be justifiable from what is observable in
  THIS chunk; do not suggest a subtask that only makes sense with hindsight of the
  event. For GOOD chunks, keep the original subtask. If a chunk is BAD because the
  vehicle stopped or crawled prematurely while the route is unfinished and the way
  ahead is clear (no red light, stop sign, close leading vehicle, or pedestrian/yield),
  suggest a subtask that has it accelerate and make forward progress along the route.
  The same applies to a chunk that waits out a usable gap at a junction, or that
  hesitates or stalls part-way through a turn: the corrective subtask is to take the gap
  and carry the turn through, NOT to keep waiting. Prefer the progress-making correction
  whenever both a progress-making and a further-slowing subtask would be defensible.
  For GOOD or null chunks, keep the chunk's ``original_subtask`` verbatim.
  DO NOT USE "reverse" or "back up" or "backwards" OR ANYTHING LIKE THIS IN THE SUBTASK.
  This will not be understood by the model and will destroy the training signal.
- suggested_reasoning: for BAD chunks whose subtask you are changing (direct AND
  precursor), write a fresh, concise chain-of-thought (1-3 sentences, present tense)
  that a driver would think BEFORE arriving at the corrected subtask - describe what is
  observed in the scene and why the corrected action is right. For precursor chunks this
  must read as anticipation from the current scene ("the crosswalk ahead is occluded by
  the parked van, so ease off now"), never as knowledge of the future event. This becomes
  the reasoning that leads to the first corrected subtask. Leave it as "" for GOOD or
  null chunks (no change needed). The suggested reasoning can reference objects in the scene, but the subtasks should not.

**IMPORTANT:** Also try to smooth the subtasks relative to the adjacent chunks' subtasks
(compare against each chunk's ``original_subtask`` above, and against the subtasks you are
assigning to its neighbours). If there are rapid changes of the subtask, you can suggest a
subtask that smooths the transition.

Return ONLY valid JSON (no markdown fences):
{{
  "chunk_credits": [
    {{
      "chunk_index": 3,
      "label": "BAD",
      "credit_source": "precursor",
      "rationale": "Holds full speed toward the crosswalk occluded by the parked van, leaving no room to stop for the 2.5s near-miss.",
      "suggested_subtasks": [
        "The vehicle cautiously reduces speed, maintaining steady lane keeping."
      ],
      "suggested_reasoning": "A parked van hides the crosswalk on the right, so the vehicle eases off the throttle now to keep a stopping margin if someone steps out."
    }},
    {{
      "chunk_index": 4,
      "label": "BAD",
      "credit_source": "direct",
      "rationale": "Overlaps the 2.5s near-miss with the pedestrian.",
      "suggested_subtasks": [
        "The vehicle smoothly decelerates to a stop, cautiously adjusting course to the left."
      ],
      "suggested_reasoning": "A pedestrian is stepping into the lane ahead on the left, so the vehicle must brake now and ease left to keep clear rather than continue at speed."
    }}
  ]
}}

Rules:
- Include exactly one entry per chunk_index listed above.
- Use null (not "none") for label when no event applies.
- Keep rationale under 50 words.
- Never exceed {num_suggestions} suggested subtasks per chunk.
- suggested_reasoning must be "" unless the chunk is BAD and you changed its subtask.
- credit_source must be "" unless the chunk is BAD.
- A chunk over which route progress did not increase, while the vehicle was free to move,
  is BAD (direct) - not null. Treat a flat stretch of route progress with no visible
  hazard as an event in its own right, with a subtask that gets the vehicle moving again.
- Only walk blame back as far as it is genuinely actionable: stop once the hazard was not
  yet observable from the vehicle's viewpoint, or the situation was still comfortably
  recoverable by the chunks that follow. Do not blanket every preceding chunk in the
  window - an unrelated chunk that merely happens to come earlier is null, not precursor.
\end{lstlisting}

\begin{lstlisting}[
    basicstyle=\ttfamily\footnotesize\color{mytextcolor},
    backgroundcolor=\color{mybackgroundcolor},
    breaklines=true,
    caption=Example subtasks.,
    label=lst:subtasks,
]
"The vehicle cautiously follows the route, maintaining steady lane keeping behind the front car.",
"The vehicle smoothly adjusts course to the right while cautiously maintaining speed behind the police car.",
"The vehicle maintains a steady course, following the black car ahead at a normal pace.",
"The vehicle remains stopped normally at the red traffic light.",
"The vehicle accelerates behind the black car at 8.8 meters, following it through the green traffic light.",
"The vehicle accelerated normally through the green traffic light.",
"The vehicle accelerates normally through the green traffic light in 4.8 meters.",
"The vehicle smoothly decelerates to a stop, cautiously adjusting course to the left due to a pedestrian.",
"The vehicle maintains a steady speed while following the route, staying behind the dark green SUV.",
"The vehicle smoothly follows the route, cautiously reducing speed through the junction with steady lane keeping.",
"The vehicle normally follows the route, maintaining reduced speed behind the front black car.",
"The vehicle accelerates steadily to follow the front black car, maintaining a straight course.",
"The vehicle turns right aggressively while accelerating through the clear junction.",
"The vehicle accelerates normally and makes a sharp left adjustment following the route.",
"The vehicle cautiously waits for a gap before normally changing lanes.",
"The vehicle turns right smoothly while accelerating to follow the maroon car.",
"The vehicle follows the route, accelerating normally and then making a sharp right adjustment.",
"The vehicle cautiously adjusts its course to follow the black car, braking if necessary for the walker.",
"The vehicle follows the route, maintaining reduced speed cautiously with slight adjustments to the left.",
"The vehicle steadily decelerates to a stop while maintaining a straight course.",
"The vehicle cautiously decelerates and adjusts course to follow the yellow car ahead.",
"The vehicle remains stopped, patiently waiting behind the stationary maroon car.",
"The vehicle remained stopped behind the maroon car 2.8 meters ahead, maintaining a steady course.",
"The vehicle decelerates smoothly to stay behind the black car ahead, driving cautiously.",
"The vehicle accelerates through a wide left turn, cautiously monitoring oncoming traffic.",
"Cautiously adjusting course, the vehicle waits for a gap before changing lanes to the lane with oncoming traffic.",
"The vehicle remains stopped behind the black car at 8.8 meters, obeying the red traffic light.",
"The vehicle proceeds through the junction normally due to a green traffic light.",
"The vehicle accelerates behind the maroon car, normally proceeding on the green traffic light.",
"The vehicle accelerates steadily as the queue ahead discharges through the green traffic light.",
"The vehicle follows the route and maintains reduced speed with a steady course.",
"The vehicle cautiously follows the route and remains stopped behind the black car to the front right.",
"The vehicle remains stopped behind the front black car due to a red traffic light, normally maintaining its position.",
"The vehicle follows the front black car forward through the green traffic light, normally maintaining its position.",
"The vehicle accelerates normally at a green traffic light.",
"The vehicle remained stopped, steadily maintaining its position behind the maroon SUV.",
"The vehicle normally follows the route, accelerating and adjusting right.",
"The vehicle cautiously waits for a gap in traffic before changing lanes.",
"The vehicle remains stopped normally due to a red traffic light.",
"The vehicle remained stopped normally due to the red traffic light.",
"The vehicle follows the route, maintaining reduced speed with a smooth rightward course adjustment.",
"The vehicle stayed stopped, waiting behind the navy car.",
"The vehicle follows the dark green car, accelerating and then sharply adjusting course to the left.",
"The vehicle stops steadily behind the dark green car.",
"The vehicle accelerates to follow the dark green SUV at 17.4 meters, normally maintaining its lane.",
"The vehicle follows the route with a smooth rightward adjustment, then a gradual leftward adjustment, normally maintaining its speed before decelerating.",
"The vehicle turns right normally, accelerating to follow the maroon car 14.6 meters ahead.",
"The vehicle remains stopped to stay behind the black car that is to the front in 8.8 meters, driving normally.",
"The vehicle accelerates normally to follow the black car in 9.5 meters.",
"The vehicle follows the route with steady lane keeping and normal acceleration.",
"Following the route, the vehicle smoothly adjusts left while maintaining reduced speed behind the yellow car.",
"The vehicle accelerates normally to follow the gray car ahead, maintaining a steady course.",
"The vehicle accelerates and makes a wide right adjustment through the junction.",
"The vehicle smoothly follows the route, normally decelerating and accelerating to match target speed.",
"The vehicle accelerates normally, maintaining a steady course before making a slight adjustment to the left.",
"The vehicle accelerates and then adjusts its course smoothly while following the route.",
"The vehicle steadily follows the route, maintaining a reduced speed behind the front black car.",
"The vehicle decelerates steadily behind the maroon car, maintaining a straight course.",
"The vehicle remained stopped behind the front black car at 9.2 meters, normally.",
"The vehicle remains stopped, cautiously following the black car ahead.",
"The vehicle remains stopped, then cautiously accelerates slightly forward to maintain position behind the maroon car.",
"The vehicle remained stopped behind the maroon car to the front right in 8.4 meters.",
"The vehicle steadily accelerates normally and maintains course along the route.",
"The car is in a driving scenario.",
"The vehicle cautiously accelerates to reach the speed limit with steady lane keeping.",
"The vehicle cautiously decelerates and makes a slight rightward adjustment to follow the black car.",
"The vehicle remains stopped behind the maroon car, normally adhering to the red traffic light.",
"The vehicle cautiously stopped, then smoothly accelerated forward, maintaining its course.",
"The vehicle cautiously waits for a gap before changing lanes.",
"The car follows the route and maintains reduced speed, normally staying behind the orange car at 10.3 meters.",
"The vehicle returns to its route with steady lane keeping, normally.",
"The vehicle remains stopped, steadily maintaining its course behind the maroon car.",
"The vehicle decelerates smoothly to follow the front car, then cautiously accelerates normally.",
"The vehicle follows the route, accelerating normally and making a slight right course adjustment.",
"The vehicle accelerates to follow the dark green SUV ahead, maintaining a steady lane keeping.",
"The vehicle normally follows the route, steadily maintaining speed while making slight right adjustments.",
"The vehicle normally accelerates to follow the front car, then abruptly decelerates to a stop.",
"The vehicle remains stopped, following the route cautiously behind the orange car in 3.1 meters.",
"The vehicle smoothly decelerates and then accelerates to follow the navy car ahead.",
"The vehicle follows the black car, accelerating and then braking cautiously for the pedestrian.",
"The vehicle follows the route, maintaining reduced speed cautiously behind the black SUV at 11.7 meters.",
"The vehicle smoothly decelerates to follow the dark green SUV ahead, then normally accelerates forward.",
"The vehicle remained stopped, cautiously preparing to follow the maroon car ahead.",
"The vehicle follows the route, steadily maintaining speed behind the black car 11.0 meters ahead.",
"The vehicle accelerates normally into the oncoming lane, then makes a slight, smooth course adjustment.",
"The vehicle follows the route, maintaining reduced speed with slight course adjustments.",
"The vehicle turns right smoothly, accelerating to stay behind the silver SUV ahead.",
"The vehicle follows the route with steady lane keeping and normally maintained reduced speed.",
"The vehicle remained stopped, waiting behind the navy car.",
"The vehicle accelerates normally while making a slight adjustment to the left.",
"The vehicle cautiously waits for a gap in traffic before changing lanes.",
"The vehicle normally follows the route, maintaining reduced speed behind the navy SUV ahead with slight right adjustments.",
"The vehicle smoothly adjusts its course leftward while steadily maintaining speed behind the maroon car.",
"The vehicle smoothly adjusts course right while normally maintaining speed behind the dark green car at 10.9 meters.",
"The vehicle cautiously decelerates to stay behind the front black car at 23.6 meters.",
"The vehicle remained stopped, following the black car ahead.",
"The vehicle cautiously makes a left turn after stopping at a stop sign.",
"The vehicle cautiously decelerates to follow the route, making slight adjustments.",
"The vehicle remains stopped normally due to the red traffic light.",
"The vehicle remains stopped normally at a red traffic light.",
"The vehicle normally makes a wide right adjustment to change lanes.",
"The vehicle normally follows the route, maintaining a reduced speed behind the navy car to the front right.",
"The vehicle cautiously waits for a gap in traffic before changing lanes.",
"The vehicle normally decelerates to stay behind the front right navy car, then accelerates.",
"The vehicle maintains steady lane keeping, cautiously following the silver car ahead at 19.2 meters.",
"The vehicle follows the route, accelerating normally to keep pace with the dark green SUV ahead.",
"The vehicle remains stopped normally due to the red traffic light in 4.8 meters.",
"The vehicle accelerates normally at the green traffic light.",
"The vehicle moves off smoothly as the traffic light turns green, maintaining steady lane keeping.",
\end{lstlisting}